\documentclass[11pt]{article}
\usepackage[utf8]{inputenc}
\usepackage{manuscript}

\DeclareAcronym{MC}{
  short=MC,
  long=Monte Carlo,
}

\DeclareAcronym{SRN}{
  short=SRN,
  long=Stochastic Reaction Network,
}

\DeclareAcronym{IS}{
  short=IS,
  long=Importance Sampling,
}

\DeclareAcronym{TT}{
  short=TT,
  long=Tensor Train,
}

\DeclareAcronym{HJB}{
  short=HJB,
  long=Hamilton-Jacobi-Bellman,
}

\DeclareAcronym{KBE}{
  short=KBE,
  long=Kolmogorov Backward Equation,
}

\DeclareAcronym{SOC}{
  short=SOC,
  long=Stochastic Optimal Control,
}

\DeclareAcronym{DP}{
  short=DP,
  long=Dynamic Programming,
}

\DeclareAcronym{CME}{
  short=CME,
  long=Chemical Master Equation,
}

\DeclareAcronym{TL}{
  short=TL,
  long=Tau Leap,
}

\DeclareAcronym{SSA}{
  short=SSA,
  long=Stochastic Simulation Algorithm,
}

\DeclareAcronym{pmf}{
  short=p.m.f.,
  long=probability mass function,
}

\DeclareAcronym{SDE}{
  short=SDE,
  long=stochastic differential equation,
}

\DeclareAcronym{ODE}{
  short=ODE,
  long=ordinary differential equation,
}

\DeclareAcronym{ALS}{
  short=ALS,
  long=alternating least squares,
}

\DeclareAcronym{AMEN}{
  short=AMEn,
  long=alternating minimal energy,
}

\title{Tensor Train Importance Sampling for Unbiased Estimation of Rare Event Probabilities for Stochastic Reaction Networks}

\author[1]{Chiheb Ben Hammouda}
\author[2]{Maksim Chupin\thanks{\href{mailto:maksim.chupin@kaust.edu.sa}{maksim.chupin@kaust.edu.sa}}}
\author[2,3]{Ra\'{u}l Tempone}

\affil[1]{\small{Mathematical Institute, Utrecht University, Utrecht, the Netherlands}}
\affil[2]{\small{King Abdullah University of Science and Technology (KAUST), Computer, Electrical and Mathematical Sciences \& Engineering Division (CEMSE), Thuwal, Saudi Arabia}}
\affil[3]{\small{Chair of Mathematics for Uncertainty Quantification, RWTH Aachen University, Aachen, Germany}}

\begin{document}

    \date{}
    \maketitle
    
    \begin{abstract}
        We consider rare-event estimation for stochastic reaction networks, where standard Monte Carlo simulation becomes inefficient due to high relative variance of the underlying random variable. We formulate variance reduction as a stochastic optimal control problem and use its linear Kolmogorov backward equation representation to construct near-optimal importance sampling propensities. The high-dimensional value function is approximated offline in low-rank tensor train format on a truncated state space, while the forward trajectories are simulated with the stochastic simulation algorithm under the same controlled propensities used in the likelihood ratio. Consequently, tensor train truncation affects the efficiency of the change of measure, but the final importance sampling estimator remains unbiased. We provide an error analysis relating the accuracy of the backward equation solution with the resulting variance. Numerical results show substantial variance and CPU-time reductions compared with standard Monte Carlo.

    \end{abstract}

    \textbf{Keywords:} Stochastic reaction networks, rare events, importance sampling, stochastic optimal control, tensor train decomposition

    \textbf{Mathematics Subject Classification (2020):} 65C05, 60J27, 15A69, 49L12
    
    \thispagestyle{plain}
    
    \setcounter{tocdepth}{1}

\section{Introduction}\label{sec:0_Intro}
In this work, we consider the problem of estimating rare event probabilities for high-dimensional \acfp{SRN}. An \ac{SRN} describes interactions between different molecule types, or species, through reaction channels. Mathematically, an \ac{SRN} is a continuous-time Markov chain $\bs{X}$ with a state space $\mathsf{X} \subseteq \mathbb{N}^d_0 = \left( \mathbb{N} \cup \{0\}\right)^d$, with applications in biochemical reactions \cite{Gillespie1976}, epidemic spread \cite{brauer2012mathematical, anderson2015stochastic}, and transcription and translation in virus kinetics \cite{srivastava2002stochastic, hensel2009stochastic}. Our goal is to estimate 
\begin{equation}
    \label{eq:rare_event_def}
    p_{\mathcal{B}} := \Prob{\bs{X}(T) \in \mathcal{B}} = \E{\indicset{ \mathcal{B}}(\bs{X}(T))},
\end{equation}
with a given set $\mathcal{B} \subset\mathsf{X}$ and final time $T$. For most  models, there is no closed-form solution to this problem, and numerical methods become computationally challenging when $p_{\mathcal{B}} \ll 1$. 

The expectation in~\eqref{eq:rare_event_def} can be estimated with \ac{MC} methods, e.g., with \ac{SSA} \cite{Gillespie1977SSA} or the \ac{TL} method \cite{Gillespie2001TauLeap}. However, slow convergence is amplified by the high relative variance of the observable $\indicset{\mathcal{B}}(\bs{X}(T))$, making the classical \ac{MC} approach infeasible. For instance, to estimate $p=10^{-6}$ with a relative accuracy of $10\%$ with a confidence level of $0.95$, one needs more than $3.8\times 10^8$ samples. There are several methods for variance reduction in the \ac{MC} scheme, such as multilevel \cite{moraes2016multilevel, warne2019simulation}, control variate \cite{backenkohler2019control}, and \ac{IS} \cite{ben2020importance, Hammouda2021OptimalIS}; we focus on \ac{IS} in this paper.

For small networks, one can approximate the \ac{pmf} by solving the \ac{CME} and applying a truncation of the state space  \cite{Munsky2006FSP, sunkara2010optimal} if necessary. This approach gives estimates of the full \ac{pmf}, not only the rare event probability $p_{\mathcal{B}}$. However, the computational complexity of solving the \ac{CME} scales exponentially with respect to the number of species in the system, which makes it unsuitable for large \acp{SRN}. This difficulty can be addressed using a variety of approaches, including a Krylov-based approach \cite{burrage2006krylov},  neural networks \cite{Gupta2021DeepCME, tang2023neural}, and low-rank tensor approximations \cite{ion2021tensor, einkemmer2026hierarchical}. However, these methods introduce deterministic error, which can be significant when estimating small probabilities. In some cases, results may be invalid due to a failure to satisfy the non-negativity condition of the probability function. In this paper, we combine \ac{TT} decomposition with an \ac{IS} method to obtain reliable and statistically unbiased estimations of rare-event probabilities.

The \ac{TT} format \cite{oseledets2011tensor}, also known as the matrix product state in the physics community \cite{verstraete2006matrix, zaletel2015time}, is a powerful technique for approximating high-dimensional functions and operators in truncated-rank form. It has been successfully applied to solve the \ac{CME} \cite{kazeev2014direct, kazeev2015tensor, dolgov2015simultaneous}, addressing the curse of dimensionality while introducing a small approximation error. The \ac{TT}-\ac{CME} methods provide an approximation \ac{pmf} that works well for probability peaks but may be unsuitable for the tails of the distribution due to the lack of the non-negativity property. While \ac{TT} usually produces accurate results, there is a lack of guarantees for finding a reliable approximation with moderate ranks using a fixed computational time. Moreover, since only the Frobenius norm of the error is controlled, the error in the rare event probability can be significant, and controlling the $\ell_1$ error comes with additional computational challenges \cite{dolgov2024tensor}. Recently, several approaches have been proposed for estimating rare events based on combining the \ac{TT} with \ac{IS} \cite{causer2022finite, cui2024deep, tyagi2026deep}.

\begin{figure}
    \centering
    \includegraphics[width=1.0\textwidth]{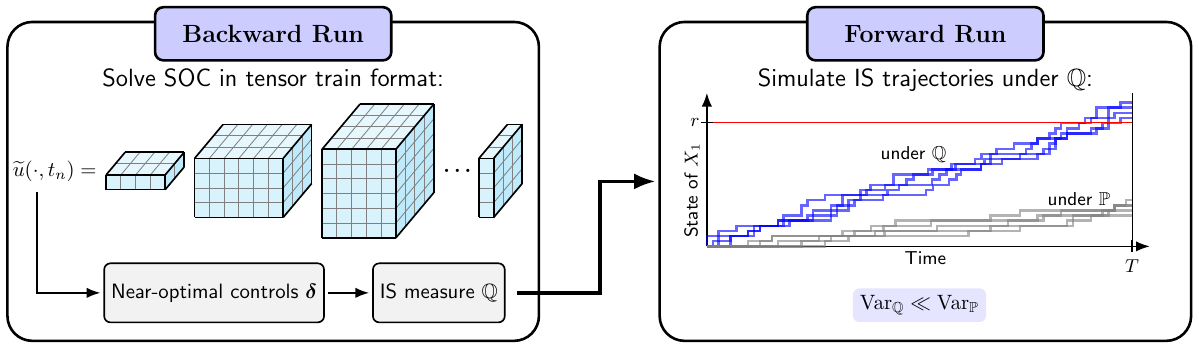}
    \caption{Schematic overview of the proposed \ac{TT}-\ac{IS} method for estimating $\Prob{X_1 (T) > r}$ with a given threshold $r$. The \ac{SOC} problem is solved backward in time in tensor train format to approximate the value function and construct a near-optimal \ac{IS} measure. This measure is then used for likelihood-weighted forward simulations. The resulting estimator is statistically unbiased and has a smaller variance compared to standard \ac{MC}.}
    \label{fig:TT_IS_diagram}
\end{figure}

In this paper, we propose a hybrid approach for rare event estimation based on \ac{TT} decomposition and \ac{IS}. The general idea is illustrated in Figure~\ref{fig:TT_IS_diagram}. Instead of applying \ac{TT} to represent a probability function, we use it to solve an auxiliary \ac{SOC} problem that leads to an efficient change of measure for \ac{IS}. With the resulting learned probability measure, we simulate trajectories with smaller variance, significantly reducing the required sample size for reliable estimation. The \ac{IS} estimator remains statistically unbiased since it weights the samples according to the likelihood of the new measure. This approach ensures that the \ac{TT} approximation error does not propagate to the quantity of interest  but only affects the efficiency of the variance reduction.

In recent prior works, the control problem for optimal \ac{IS} was addressed with either an observable-dependent neural ansatz \cite{Hammouda2021OptimalIS} or a Markovian projection \cite{hammouda2024automated}. The former may need to be redesigned when the observable changes, while the latter may discard important species and reactions implicitly linked to the rare event (as any model reduction method does). In contrast, the proposed \ac{TT} approach keeps all states and reactions in the system and provides a low-rank approximation of the value function. Another related recent work \cite{badolle2025interpretable}  uses the same \ac{IS} scheme (derived from the Doob's h-transform) and introduces another learning method based on neural network approximation of the Koopman operator under the exponential ergodicity assumption.

The main contribution of this paper can be summarized as follows: 
\begin{itemize}
  \item A continuous-time \ac{SOC} formulation of the \ac{IS} change of measure and a connection between the \ac{HJB} equation and the \ac{KBE}, which reduces the \ac{SOC} problem to a linear equation and demonstrates the equivalence of the \ac{SOC} approach \cite{Hammouda2021OptimalIS, hammouda2024automated} and the Doob's h-transform change of measure \cite{corstanje2025guided, badolle2025interpretable}.
  \item \ac{TT}-\ac{IS} algorithm for unbiased rare-event estimation, combining a \ac{TT} approximation of the \ac{KBE} with \ac{IS} using \ac{TT}-induced controlled propensities and unbiased \ac{SSA}-based simulation.
  \item An error analysis showing how an approximation error in the value function controls the variance of the resulting \ac{IS} estimator (Section~\ref{subsec:error_analysis}).
  \item Numerical examples with four-, six-, and 15-dimensional \acp{SRN} (Section~\ref{sec:4_Numerics}) demonstrating significant computational advantages compared to the standard \ac{MC} method. 
\end{itemize}

The outline of this paper is as follows. Section~\ref{sec:1_SRN} provides a short introduction to 
\acp{SRN}, Section~\ref{sec:2_IS_SOC} provides details on \ac{IS} and the related \ac{SOC} problem. Section~\ref{sec:3_TT_IS} explains the \ac{TT} decomposition and the overall algorithm for \ac{TT}-\ac{IS} method, followed by numerical examples in Section~\ref{sec:4_Numerics} and a final discussion.

\section{Stochastic Reaction Networks}\label{sec:1_SRN}
Consider a reaction system with species (or agents) $S_1, \dots, S_d$ and reactions
$$ \nu_{1,k}^{-} S_1 + \dots + \nu_{d,k}^{-} S_d \quad \longrightarrow \quad \nu_{1,k}^{+} S_1 + \dots + \nu_{d,k}^{+} S_d , \qquad k=1, \dots, K, $$
with reaction coefficients $\nu_{i,k}^{-}$ and $\nu_{i,k}^{+}$. Let $\bs{X}(t) = \left( X_1(t), X_2(t), ..., X_d(t) \right)^\top \in \mathsf{X} \subseteq \mathbb{N}_0^d$ be the counts of molecules of each species at time $t$. In a low copy number regime, the state vector $\bs{X}$ is modeled as a continuous-time Markov chain  defined on a probability space $\left( \Omega, \mathcal{F}, \mathbb{P} \right)$ with transition probabilities:
\begin{equation}
    \Probcond{ \bs{X}(t+\tau) = \bs{x}+\bs{y} }{ \bs{X}(t) = \bs{x} } = \sum_{k:\bs{\nu}_k=\bs{y}} a_k (\bs{x}) \tau + O(\tau^2), \qquad \tau \geq 0,
\end{equation}
where $\bs{\nu}_k = \left( \nu_{1,k}^{+} - \nu_{1,k}^{-}, \ldots,  \nu_{d,k}^{+} - \nu_{d,k}^{-} \right)^{\top}$ are stoichiometric vectors and $a_k: \mathsf{X} \to \mathbb{R}_{\geq 0}$ are non-negative propensity functions for each reaction $k=1,\ldots,K$. In this paper, we mostly focus on propensities that obey the law of mass action kinetics \cite{erdi1989mathematical}: 
\begin{equation}\label{eq:mass_action}
    a_k(\bs{x}) = \begin{cases}
        \theta_k \prod\limits_{i=1}^d \frac{x_i!}{(x_i-\nu_{i,k}^{-})!} & \text{ if} \,\, \forall i \,\, x_i \geq \nu_{i,k}^{-} \\
        0 & \text{ otherwise},
    \end{cases}
\end{equation}
however, the results may be extended for other types of propensity functions. 

The dynamics of $\bs{X}$ can be written via the random time change representation \cite{Ethier1986MarkovProcess}:
\begin{equation}
    \label{eq:rtc_orig}
    \bs{X}(t) = \bs{x}_0 + \sum_{k=1}^{K} N_k(t) \bs{\nu}_k, \quad N_k(t) := P_k \left( \int_0^t a_k \left( \bs{X}(s) \right) \, \diff s \right),
\end{equation}
where $\bs{x}_0$ is a given initial state, $P_1, \dots, P_K$ are mutually independent unit-rate Poisson processes, and, consequently, $N_k(t)$ are reaction counting processes obtained by the random time change representation. A sigma algebra $\mathcal{F}_t := \sigma \left( N_k(s) : 0 \leq s \leq t, k=1,\dots,K \right)$ represents all information about all reactions on the interval $[0,t]$.

An equivalent characterization of $\bs{X}$ can be encoded with its infinitesimal generator $\mathcal{G}$, defined as
\begin{equation}\label{eq:generator}
    \mathcal{G} [\varphi] (\bs{x}) = \sum_{k=1}^{K} a_k(\bs{x}) \left( \varphi(\bs{x}+\bs{\nu}_k) - \varphi(\bs{x}) \right), \quad \varphi:\mathsf{X} \to \mathbb{R}.
\end{equation}
The adjoint operator $\mathcal{G}^{\ast}$ defines the \ac{CME}, $\frac{\diff}{\diff t} p = \mathcal{G}^{\ast} p$ where $p(\bs{x},t) := \Prob{\bs{X}(t)=\bs{x}}$ is a \ac{pmf} of $\bs{X}$; moreover, the operator $\mathcal{G}$ likewise induces the corresponding backward equation (see~\eqref{eq:KBE}).

In this paper, we only consider non-explosive \acp{SRN}, which means 
\begin{equation}\label{eq:assumption_non_expl}
    \lim_{N \to \infty} \Probcond{\sum_{k=1}^K N_k(t) > N}{\bs{X}(0)=\bs{x}} = 0, \qquad \text{for all } t>0, \bs{x} \in \mathsf{X}.
\end{equation}
We refer to~\cite{Meyn_Tweedie_1993, anderson2018non} for some sufficient conditions for~\eqref{eq:assumption_non_expl} to hold.

Our goal is to estimate $\E{g(\bs{X}(T))}$ for a given final time $T$ and observable function $g$ such that $g(\bs{X}(T))$ has a finite variance. This general problem statement includes the rare event probabilities \eqref{eq:rare_event_def} via $g = \indicset{\mathcal{B}} $.

\subsection{Monte Carlo Estimator}\label{subsec:MC}
The standard \ac{MC} method estimates $p = \E{g(\bs{X}(T))}$ with
\begin{equation}\label{eq:MC_estimator}
    p_{M} = \frac{1}{M} \sum_{m=1}^{M} Y(\omega_m), \qquad Y := g \left( \bs{X}(T) \right),
\end{equation}
where $\omega_1, \dots, \omega_M \in \Omega$ are independent draws from $\mathbb{P}$. One can use \ac{SSA} \cite{Gillespie1977SSA} to generate exact (unbiased) samples of $\bs{X}(T)$.

The relative error of the \ac{MC} estimator is given asymptotically by 
\begin{equation}
    \label{eq:MC_error}
    \Prob{  \frac{ \abs{ p - p_{M} } }{ \abs{p} } \leq \frac{C_{1-\alpha}}{\sqrt{M}} \frac{ \sqrt{\Var{Y}} }{ \abs{p} }  } \overset{M \to \infty}{\longrightarrow} 1 - 2\alpha.
\end{equation}
where $C_{1-\alpha}$ is the corresponding quantile of the standard normal distribution. The \ac{MC} method might require an extremely large number of samples $M$ to reach a certain accuracy if the variance is high relative to $p^2$.

\subsection{Importance Sampling}\label{subsec:IS}
Let $\mathbb{Q}$ be a probability measure on $\left(\Omega,\mathcal{F}\right)$, such that  $\mathbb{P}$ is absolutely continuous with respect to $\mathbb{Q}$, then
\begin{equation}
\label{eq:IS_expectation}
    \EQ{ g(\bs{X}(T)) L } = \EP{g(\bs{X}(T))},
\end{equation}
where $L := \frac{\diff \mathbb{P}}{\diff \mathbb{Q}}$ is a Radon–Nikodym derivative (also called a likelihood of the new measure $\mathbb{Q}$).

The \ac{IS} estimator is 
\begin{equation}\label{eq:IS_estimator}
    \bar{p}_{M} = \frac{1}{M} \sum_{m=1}^{M} Y_{\text{IS}} (\bar{\omega}_m), \qquad Y_{\text{IS}} := g \left( \bs{X}(T) \right) L,
\end{equation}
where $\bar{\omega}_1, \dots, \bar{\omega}_M \in \Omega$ are independent draws from $\mathbb{Q}$. If one can simulate $\bs{X}$ and $L$ exactly, then the \ac{IS} estimator is unbiased due to~\eqref{eq:IS_expectation} and the error of $\bar{p}_M$ is given by
\begin{equation}
    \label{eq:IS_error}
    \mathbb{Q} \left\{  \frac{ \abs{ p - \bar{p}_{M} } }{ \abs{p} } \leq \frac{C_{1-\alpha}}{\sqrt{M}} \frac{ \sqrt{\VarQ{Y_{\text{IS}}}} }{ \abs{p} }  \right\} \overset{M \to \infty}{\longrightarrow} 1 - 2\alpha,
\end{equation}
the only difference from \eqref{eq:MC_error} is the variance term. 

The \ac{IS} method boils down to finding a suitable probability measure, such that $\VarQ{Y_{\text{IS}}}$ is as small as possible (ideally zero). In practice there is a tradeoff between the computational cost of finding $\mathbb{Q}$ and simulating the necessary number of samples of $\bs{X}(T,\bar{\omega})$ to achieve the desired accuracy. On the one hand, one can trivially set $\mathbb{Q} = \mathbb{P}$ and get the same variance. On the other hand, it is possible to define $\mathbb{Q}$ by setting $L := \frac{p}{g(\bs{X}(T))}$ if $g$ is strictly positive and obtain a zero-variance estimator, allowing us to get $p_{\mathcal{B}}$ with just one sample, but computing such a change of measure would be as difficult as solving the original problem.

\section{Importance sampling with Optimal Control}\label{sec:2_IS_SOC}
\subsection{Optimal Importance Sampling}
In this section, we introduce a class of considered \ac{IS} measures, state the corresponding optimization problem, and derive the \ac{HJB} equation. It can be seen as a continuous-time extension of optimal change of measure for \ac{TL} scheme \cite{Hammouda2021OptimalIS, hammouda2024automated}.

For \acp{SRN}, it is natural to consider a class of \ac{IS} measures that change intensities of the reaction counting processes $\{ N_k \}_{k=1}^K$ in \eqref{eq:rtc_orig}. Under the reference measure $\mathbb{P}$, each process $N_k$ has intensity $t \mapsto a_k(\bs{X}(t))$. We aim to find a new measure $\mathbb{Q}^{\bs{\delta}}$ such that $N_k$ has intensity $t \mapsto \delta_k(\bs{X}(t),t)$ under $\mathbb{Q}^{\bs{\delta}}$ for some deterministic non-negative function $\delta_k$. Equivalently, the process $\bs{X}$ becomes an \ac{SRN} with time-dependent propensities $\bs{\delta} = \{ \delta_k \}_{k=1}^K$ and can be expressed as
\begin{equation}\label{eq:rtc_is}
    \bs{X}(t) = \bs{X}(0) + \sum_{k=1}^{K} \bar{P}_k \left( \int_0^t \delta_k \left( \bs{X}(s), s \right) \, \diff s \right) \bs{\nu}_k,
\end{equation}
where $\bar{P}_1, \dots, \bar{P}_K$ are mutually independent unit-rate Poisson processes under $\mathbb{Q}^{\bs{\delta}}$. Note that the process $\bs{X}$ is the same as in \eqref{eq:rtc_orig}; we only introduce a new representation which will define $\mathbb{Q}^{\bs{\delta}}$. Since $P_k$ are no longer unit-rate Poisson processes under $\mathbb{Q}^{\bs{\delta}}$, it is more convenient to work with $\bar{P}_k$ and representation~\eqref{eq:rtc_is}.

\begin{lemma}\label{lemma:likelihood}
    Let  $\mathcal{T}_k(t)$ be the set of jump times of $N_k$ up to time $t$. Assume that propensities $\bs{\delta}$ are non-negative and satisfy
    \begin{equation}\label{eq:assumption_delta_eqv_a}
         \delta_k(\bs{x},t) > 0 \Leftrightarrow a_k(\bs{x}) > 0  \text{ for all } (\bs{x}, t), \quad k=1,\dots,K
    \end{equation}
    Moreover, assume that the process\footnote{Here and throughout this paper, we use the convention that $\frac{0}{0}=1$.}
    \begin{equation}\label{eq:likelihood}
        L^{\bs{\delta}}(t) := \prod_{k=1}^{K} \left[\exp \left( - \int_{0}^{t} \left( a_k(\bs{X}(s)) - \delta_k(\bs{X}(s),s) \right) \, \diff s \right) \prod_{\tau \in \mathcal{T}_k(t)} \frac{a_k(\bs{X}(\tau^-))}{\delta_k(\bs{X}(\tau^-), \tau^-)} \right],
    \end{equation}
    satisfies
    \begin{equation}\label{eq:assumption_lik}
        \EP{ \left( L^{\bs{\delta}}(t) \right)^{-1} } = 1, \quad t \in [0,T].
    \end{equation}
    Then $\left( L^{\bs{\delta}}(t) \right)^{-1}$ is valid Radon-Nikodym derivatives on $\mathcal{F}_t$ with $t \in [0,T]$. Moreover,   
    \begin{equation}\label{eq:Q_def}
        \mathbb{Q}^{\bs{\delta}}(A) := \EP{ \left( L^{\bs{\delta}}(t) \right)^{-1} \mathds{1}_{A} } \text{ for any } A \in \mathcal{F}_t
    \end{equation}
    defines a probability measure $\mathbb{Q}^{\bs{\delta}}$ (equivalent to $\mathbb{P}$) such that \eqref{eq:rtc_is} holds and $\left. \frac{\diff \mathbb{P}}{\diff \mathbb{Q}^{\bs{\delta}}} \right|_{\mathcal{F}_t} = L^{\bs{\delta}}(t)$.

\end{lemma}
\begin{proof}
    The proof is given in Appendix~\ref{appendix:proof_likelihood}.
\end{proof}

Note that the equivalence of the measures and~\eqref{eq:assumption_non_expl} implies that the process $\bs{X}$ is also non-explosive under $\mathbb{Q}^{\bs{\delta}}$. The assumption~\eqref{eq:assumption_lik} is non-trivial and imposes additional conditions on propensities $\bs{\delta}$; we refer to \cite{wang2021validity, corstanje2025guided} for details. In Section~\ref{subsec:comp_algorithm}, we provide a computational method for constructing propensities $\{ \widetilde{\delta}_k \}_{k=1}^K$ that satisfy the assumptions of Lemma~\ref{lemma:likelihood}.

Further, we only consider propensities $\bs{\delta}$ from the admissible set $\mathcal{A}$ defined by the following conditions:
\begin{enumerate}
    \item All $\delta_k(\bs{x},t)$ are uniformly right continuous in $t$ and measurable;
    \item Assumptions~\eqref{eq:assumption_delta_eqv_a} and~\eqref{eq:assumption_lik} hold;
    \item \label{item:assumption_ratio_bounded} All propensity ratios are bounded:
    $$
        0 < c \leq \frac{\delta_k(\bs{x},t)}{a_k(\bs{x})} \leq C < \infty
    $$
    whenever $a_k(\bs{x}) > 0$.
\end{enumerate}

Let us find $\bs{\delta} \in \mathcal{A}$ that minimize the second moment (and hence the variance) under $\mathbb{Q}^{\bs{\delta}}$. Following \cite{Hammouda2021OptimalIS, hammouda2024automated}, we use an optimal control approach. Consider $\bs{\delta}$ as control parameters and define a cost function 
\begin{equation}\label{eq:cost_function}
    J(\bs{x},t, \bs{\delta}) := \EQconddelta{ \left( g(\bs{X}(T)) \frac{L^{\bs{\delta}}(T)}{L^{\bs{\delta}}(t)} \right)^2  }{ \bs{X}(t) = \bs{x} },
\end{equation}
and a corresponding value function
\begin{equation}\label{eq:value_function_hjb}
    v(\bs{x}, t) := \inf_{\bs{\delta} \in \mathcal{A}} J(\bs{x},t, \bs{\delta}).
\end{equation}
The factor $\frac{L^{\bs{\delta}}(T)}{L^{\bs{\delta}}(t)}$ represents a likelihood of the new measure in the interval $(t,T]$, therefore $J(\bs{x}, t, \bs{\delta})$ only depends on the future  controls. Note that the cost $J$ can in principle be infinite, but the value function $v$ is bounded:
\begin{equation}\label{eq:v_pointwise_bound}
    \left( \EPcond{g(\bs{X}(T))}{\bs{X}(t)=\bs{x}} \right)^2 \leq v(\bs{x},t) \leq \EPcond{(g(\bs{X}(T)))^2}{\bs{X}(t)=\bs{x}}.
\end{equation}
The lower bound follows from Jensen’s inequality and~\eqref{eq:IS_expectation}, the upper bound is obtained from choosing $\delta_k(\bs{x},\cdot) = a_k(\bs{x})$ for all $k=1,\dots,K$.

 We additionally assume that there exist uniform bounds for $v$. That is, for some $c_v, C_v > 0$ (independent of $\bs{x},t$) 
\begin{equation}\label{eq:assumption_v_bounded}
    c_v \leq v(\bs{x}, t) \leq C_v, \quad \bs{x} \in \mathsf{X}, t \in [0,T].
\end{equation}
A simple sufficient condition for~\eqref{eq:assumption_v_bounded} can be derived from the pointwise bounds~\eqref{eq:v_pointwise_bound}. For example, one may assume that the observable $g$ itself is bounded with a positive lower bound (see~\eqref{eq:assumption_g_bounds}).

Next, we apply the dynamic programming principle to the \ac{SOC} problem~\eqref{eq:value_function_hjb}; the result is summarized in the following theorem.

\begin{theorem}[\acf{HJB} equation]\label{th:HJB}
    Assume~\eqref{eq:assumption_v_bounded} holds; the value function $v$ is continuously differentiable in $t$ and satisfies the dynamic programming principle. Then $v$ solves the \ac{HJB} equation:
    \begin{equation}\label{eq:HJB}
    \begin{aligned}
        v(\bs{x},T) &= g^2(\bs{x}) \\
        \frac{\diff}{\diff t} v(\bs{x},t) &= - 2 \sum_{k=1}^K a_k(\bs{x}) \left(  \sqrt{v(\bs{x},t)v(\bs{x}+\bs{\nu}_k,t)} - v(\bs{x},t)  \right), \quad t \in [0,T],
    \end{aligned}
    \end{equation}
    and the optimal controls are given by
    \begin{equation}\label{eq:HJB_controls}
        \delta_k^{\ast}(\bs{x},t) = a_k(\bs{x}) \sqrt{\frac{v(\bs{x}+\bs{\nu}_k, t)}{v(\bs{x}, t)}}, \qquad k = 1,\dots, K,
    \end{equation}
\end{theorem}
\begin{proof}
    The proof is given in Appendix~\ref{appendix:HJB}.
\end{proof}

The \ac{HJB} equation \eqref{eq:HJB} has two main difficulties: nonlinearity and the curse of dimensionality (as it is posed for all states $\bs{x} \in \mathsf{X}$). The latter issue was addressed in  \cite{Hammouda2021OptimalIS} via neural network for approximating controls based on a discrete-time version of the \ac{HJB} equation. In \cite{hammouda2024automated}, the authors applied Markovian projection to reduce the dimension of the \ac{SRN} and solved low-dimensional \ac{HJB}. 

In the following sections, we introduce an equivalent linear formulation of \eqref{eq:HJB} and apply the \ac{TT} decomposition to efficiently compute a low-rank approximation for the solution to the \ac{SOC} problem~\eqref{eq:value_function_hjb}.

\subsection{Connection to Kolmogorov Backward Equation}
Let us define a modified value function $u(\bs{x}, t) := \sqrt{v (\bs{x}, t)}$ (note that $v$ is non-negative by definition), then the equation \eqref{eq:HJB} transforms to the \ac{KBE}.

\begin{corollary}[Equivalent \ac{KBE} formulation for the \ac{HJB} equation]\label{th:KBE}
    Let   $u(\bs{x}, t) := \sqrt{v (\bs{x}, t)}$, then, under the assumptions of Theorem~\ref{th:HJB}, $u$ solves
    \begin{equation}
    \label{eq:KBE}
    \begin{aligned}
        u(\bs{x}, T) &= \abs{g (\bs{x})} \\
        \frac{\diff}{\diff t} u(\bs{x},t) &= -\mathcal{G} u (\bs{x},t) = - \sum_{k=1}^{K} a_k (\bs{x}) \left( u(\bs{x} + \bs{\nu}_k,t)  - u(\bs{x},t) \right) \\
    \end{aligned}
    \end{equation}
    and the optimal controls are given by
    \begin{equation}\label{eq:KBE_delta}
        \delta_{k}^{\ast} (\bs{x}, t) = a_k(\bs{x}) \frac{{u(\bs{x}+\bs{\nu}_k, t)}}{{u(\bs{x}, t)}}.
    \end{equation}
\end{corollary}
\begin{proof}
    The proof is given in Appendix~\ref{appendix:proof_HJB_KBE}
\end{proof}

Since $u$ solves the \ac{KBE}, it can be interpreted as the following conditional expectation \cite{Moraes2015PhDThesis}: 
\begin{equation}
    \label{eq:value_function_kbe}
    u(\bs{x}, t) = \EPcond{\abs{g\left(\bs{X}(T)\right)}}{\bs{X}(t)=\bs{x}}
\end{equation}
for all $\bs{x} \in \mathsf{X}$ and $t\in[0,T]$.

The \ac{KBE} formulation connects the \ac{SOC}-\ac{IS} framework introduced in \cite{Hammouda2021OptimalIS, hammouda2024automated} with the Doob’s h-transform \cite{corstanje2025guided, badolle2025interpretable}. Moreover, a logarithmic transformation $u \mapsto - \log(u)$ can potentially show equivalence to the Donsker-Varadhan variational formulation \cite{hartmann2017variational, munker2024generic}. 

\begin{corollary}[Zero variance controls]\label{cor:zero_var}
    Let $g(\bs{x}) > 0$ for all $\bs{x} \in \mathsf{X}$ (or $g(\bs{x}) < 0$ for all $\bs{x} \in \mathsf{X}$), then, under the assumptions of Theorem~\ref{th:HJB}, the optimal controls $\bs{\delta}^{\ast}$ provide
    \begin{equation}\label{eq:zero_var2}
        \VarQstar{g(\bs{X}(T)) {L^{\bs{\delta}^{\ast}}(T)}} = 0.
    \end{equation}
\end{corollary}
\begin{proof}
    The proof is given in Appendix~\ref{appendix:proof_zero_var}
\end{proof}

\begin{remark}\label{remark:shift_indic}
    The observable for the rare event probabilities $g(\bs{x}) = \indicset{\mathcal{B}}(\bs{x})$ does not fulfill the assumptions of Theorem~\ref{th:HJB} (and Corollaries~\ref{th:KBE},~\ref{cor:zero_var}). To bypass this, we define a shifted observable $g_c(\bs{x}) := \indicset{\mathcal{B}}(\bs{x}) + c$ with small $c > 0$ and use
    \begin{equation}
        \label{eq:g_shift}        
        p_{\mathcal{B}} = \EP{g_c(\bs{X}(T))} - c.
    \end{equation}
    That is, we can estimate $p_{\mathcal{B}}$ using the observable $g_c$, which satisfies all the required assumptions. 
\end{remark}

The optimal solution to the \ac{SOC} problem satisfying~\eqref{eq:zero_var2} corresponds to the ideal case discussed in Section~\ref{subsec:IS} where expectation of $g$ provides the best measure $\mathbb{Q}^{\ast}$ for estimating this expectation. Indeed, if we solved the \ac{KBE}, the solution to the original problem would be given by $u(\bs{x}_0, 0)$ and there is no need to use \ac{IS} to estimate it. In practice, we can only obtain approximations of $u$ and, therefore, use \ac{IS} with approximate controls.

\section{Tensor Train for Optimal Importance Sampling}\label{sec:3_TT_IS}
While the \ac{KBE} formulation~\eqref{eq:KBE} removes non-linearity from the \ac{SOC} problem, it still suffers from the curse of dimensionality. In this section, we explain how to apply the \ac{TT} decomposition to efficiently approximate the value function in high-dimensional settings. For simplicity, we assume $\mathsf{X} = \mathbb{N}^d_0$. From now on, we only consider truncated state space $\mathsf{X}_{\bs{n}} := \{ \bs{x} \in \mathsf{X} : x_i < n_i, \, i = 1,\dots,d \}$ parameterized by upper bounds $\bs{n} = (n_1, \dots, n_d)$ for each entry.

\subsection{Tensor Train Decomposition}
Here, we briefly introduce a general \ac{TT} decomposition \cite{oseledets2011tensor}. Consider a tensor ($d$-dimensional array) $\textbf{u} \in \mathbb{R}^{n_1 \times n_2 \times \cdots \times n_d}$ that stores values of some function from $\mathsf{X}_{\bs{n}}$ to $\mathbb{R}$. The tensor has $O(n^d)$ storage complexity with $n=\max (n_1,\ldots,n_d)$, leading to prohibitively expensive computations for large $d$. The \ac{TT} decomposition represents $\textbf{u}$ as a product of low-dimensional tensors; each element $\textbf{u}(\bs{i}) \in \mathbb{R}$, where $\bs{i} = (i_1,\dots,i_d)$ is a multi-index, can be computed as
\begin{equation}\label{eq:TT_decomposition}
    \textbf{u}(\bs{i}) = \sum_{r_1=1}^{R_1} \ldots \sum_{r_{d-1}=1}^{R_{d-1}} {U}^{(1)}({1, i_1, r_1}) {U}^{(2)}({r_1, i_2, r_2}) \ldots {U}^{(d)}({r_{d-1}, i_d, 1}),
\end{equation}
where $\bs{U}^{(k)} \in \mathbb{R}^{R_{k-1} \times n_k \times R_k}$ are called \ac{TT}-cores and the values $\bs{R} := (1,R_1, \dots, R_{d-1}, 1)$ are called \ac{TT}-ranks; $R_0=R_d=1$ are fixed to ensure that $\textbf{u}(\bs{i})$ is a scalar value. The \ac{TT} approximation can be computed with SVD decompositions of $d-1$ unfolding matrices of the full tensor,  or it can be directly assembled in the \ac{TT} format based on other low-rank formats \cite{oseledets2011tensor}.

The storage required for \ac{TT} representation is $O(dnR^2)$, where $R = R_{\text{max}}(\textbf{u}) := \max_i R_i$ is the maximum TT-rank of $\textbf{u}$. If the ranks are moderate, this leads to a significant reduction in storage and computational cost. For instance, a 10-dimensional tensor with $n=20$ requires $\sim 74 \,\text{TiB}$ of storage (in double precision), while the corresponding \ac{TT} approximation with all ranks equal to $15$ takes only $0.28\,\text{MiB}$. Similar to SVD for matrices, the \ac{TT} ranks can be truncated to obtain a more compact representation with error control in the Frobenius norm.

In the same way, one can represent linear operators in the \ac{TT} format. Consider a linear operator $\textbf{M}: \mathbb{R}^{n_1 \times \ldots \times n_d} \to \mathbb{R}^{n_1 \times \ldots \times n_d}$, i.e., $\textbf{M}$ is tensor analogue of a square matrix. The \ac{TT} decomposition of $\textbf{M}$ represents each element $\textbf{M}({\bs{i}\bs{j}}) \in \mathbb{R}$, where $\bs{i}\bs{j} = (i_1,\dots,i_d, j_1,\dots,j_d)$ is a multi-index, via
\begin{equation}\label{eq:TT_matrix_decomposition}
  \textbf{M}(\bs{i} \bs{j}) = \sum_{r_1=1}^{R_1} \ldots \sum_{r_{d-1}=1}^{R_{d-1}} {M}^{(1)}(1, i_1, j_1, r_1) {M}^{(2)}(r_1, i_2, j_2, r_2) \cdots {M}^{(d)}(r_{d-1}, i_d, j_d, 1),
\end{equation}
where ${M}^{(k)}\in \mathbb{R}^{R_{k-1} \times n_k \times n_k \times R_k}$ are the \ac{TT}-cores of $\textbf{M}$. The storage required for \ac{TT} representation of $\textbf{M}$ is $O(dn^2R^2)$, where $R$ is the maximum rank.

The main advantage of the \ac{TT} decomposition is that many operations, such as scalar multiplication, addition, and matrix-vector multiplication, can be performed directly in the \ac{TT} format. Although these operations may increase the tensor ranks, the resulting ranks can be controlled by applying rank truncation (\ac{TT} rounding). This procedure can be performed efficiently using a sequence of standard QR and singular value decomposition (SVD) factorizations \cite{oseledets2011tensor}.

For our purposes, the main challenge is to solve a linear systems $\textbf{u}=\textbf{M}^{-1}\textbf{b}$. Unfortunately, there is no explicit method to compute it in the \ac{TT} format. One can approximate the solution via optimization-based iterative algorithms, such as \ac{ALS} \cite{holtz2012alternating, grasedyck2015variants} or \ac{AMEN} \cite{dolgov2014alternating}.

\subsection{Tensor Train for Kolmogorov Backward Equation}\label{subsec:TT_KBE}
Since the \ac{KBE}~\eqref{eq:KBE} is adjoint to the \ac{CME}, we can employ the known \ac{TT}-\ac{CME} solvers \cite{dolgov2015simultaneous, kazeev2014direct, kazeev2015tensor}. The only difference is the boundary condition for truncation of the infinite state space. For the probability function in \ac{CME}, it is natural to set the probability to zero for states outside of $\mathsf{X}_{\bs{n}}$; this can also be interpreted as setting propensities of reactions starting from $\mathsf{X} \setminus \mathsf{X}_{\bs{n}}$ to zero \cite{Munsky2006FSP}.
For the \ac{KBE}, we assume that the value function is constant at the boundary; that is,  $u(\bs{x}+\bs{\nu}_k,t) = u\left(\bs{x},t\right)$ if $(\bs{x}+\bs{\nu}_k) \not\in \mathsf{X}_{\bs{n}}$ and $\bs{x} \in \mathsf{X}_{\bs{n}}$. Equivalently, this can be imposed by setting to zero propensities of reactions resulting in states outside of $\mathsf{X}_{\bs{n}}$. We implement this truncation by replacing the original generator $\mathcal{G}$~(see~\eqref{eq:generator}) with its truncated version $\mathcal{G}_{\bs{n}}$, defined as
\begin{equation}\label{eq:generator_truncated}
    \mathcal{G}_{\bs{n}} [\varphi] (\bs{x}) = \sum_{k=1}^{K} \begin{cases}
        a_k(\bs{x}) \left( \varphi(\bs{x}+\bs{\nu}_k) - \varphi(\bs{x}) \right), & \bs{x}+\bs{\nu}_k \in \mathsf{X}_{\bs{n}}  \\
        0, & \text{otherwise},
    \end{cases}
\end{equation}
for all $\varphi: \mathsf{X}_{\bs{n}} \to \mathbb{R}$. This is equivalent to solving the~\ac{KBE} for a truncated process $\bs{X}_{\bs{n}}$. The process $\bs{X}_{\bs{n}}$ is an \ac{SRN} on the state space $\mathsf{X}_n$ with the same stoichiometry as $\bs{X}$  and propensity functions
\begin{equation}
    \label{eq:propensity_truncation}
    a_k^{\bs{n}}(\bs{x}) := a_k(\bs{x}) \cdot \indicset{\mathsf{X}_{\bs{n}}} (\bs{x} + \bs{\nu}_k), \qquad k = 1,\dots, K.
\end{equation}

To construct a \ac{TT} operator $\textbf{G}_{\bs{n}}$ corresponding to $\mathcal{G}_{\bs{n}}$, we start by defining shift matrices $\textbf{S}^{i, \mu} \in \mathbb{R}^{n_i \times n_i}$:
$$
    \textbf{S}^{i, \mu} ({\alpha, \beta}) := \begin{cases} 1, & \beta = \alpha+\mu \\ 0, & \text{otherwise} \\ \end{cases}, \quad\quad \alpha, \beta \in \{1,\dots, n_i\}.
$$
Now we can write $\textbf{G}_{\bs{n}}$ via Kronecker products:
\begin{equation}\label{eq:TT_KBE_matrix}
  \textbf{G}_{\bs{n}} = \sum_{k=1}^{K} \text{diag}\left( \textbf{a}_k^{\bs{n}} \right) \left(  \bigotimes_{i=1}^d \textbf{S}^{i,\nu_{ik}} - \textbf{I}  \right),
\end{equation}
here $\textbf{a}_k^{\bs{n}} = \{ a_k^{\bs{n}} (\bs{x}), \bs{x} \in \mathsf{X}_{\bs{n}} \}$ are tensors of the modified propensity values~\eqref{eq:propensity_truncation} for each reaction $k=1,\ldots, K$, $\text{diag}(\cdot)$ is a corresponding diagonal operator, and $\textbf{I}$ is the identity operator on $\mathbb{R}^{n_1\times\dots\times n_d}$. From the structure of $\textbf{G}_{\bs{n}}$, one can show that $R_{\text{max}}(\textbf{G}_{\bs{n}}) \leq 2 \sum_{k=1}^{K} R_{\text{max}} \left( \textbf{a}_k^{\bs{n}} \right)$ using a result from \cite{dolgov2015simultaneous} for the forward operator (transposed to~\eqref{eq:TT_KBE_matrix}). If propensities are given by~\eqref{eq:mass_action}, then $R_{\text{max}}(\textbf{G}_{\bs{n}}) \leq 2K$ since all $a_k^{\bs{n}}$ are separable functions.

Given the observable tensor $\textbf{g} = \{ g(\bs{x}), \bs{x} \in \mathsf{X}_{\bs{n}}\}$ in the \ac{TT} format, one can solve the \ac{KBE}~\eqref{eq:KBE} with standard numerical \ac{ODE} integrators and obtain a \ac{TT} approximation of the value function $u$. The simplest approach is to introduce a uniform time grid $\{ \eta \Delta t \}_{\eta=0}^{N_t}$ with $\Delta t = T/N$ and apply the implicit Euler method:
\begin{equation}\label{eq:TT_Euler}
  \begin{aligned}
    \widetilde{\textbf{u}}_N &= \textbf{g}, \\
    \widetilde{\textbf{u}}_{\eta} &= (\textbf{I} - \Delta t \textbf{G}_{\bs{n}} )^{-1} \widetilde{\textbf{u}}_{\eta+1}, \quad \eta = N-1, N-2,  \ldots, 0, \\
  \end{aligned}
\end{equation}
all operations are performed in \ac{TT} format.

More advanced \ac{ODE} discretizations can be considered, such as simultaneous space-time approximation \cite{dolgov2015simultaneous, ion2021tensor} or the projector-splitting method \cite{lubich2015time}. In this paper, we employ a simple discretization~\eqref{eq:TT_Euler} and focus on the overall \ac{TT}-\ac{IS} algorithm. 

\subsection{Computational Algorithm}\label{subsec:comp_algorithm}
Algorithm~\ref{alg:TT_IS} presents the overall \ac{TT}-\ac{IS} scheme consisting of two main steps. The first step, called backward run, is to solve the \ac{KBE}~\eqref{eq:KBE} in the \ac{TT} format (Section~\ref{subsec:TT_KBE}). The second step, called forward run, is to simulate \ac{IS} trajectories based on \ac{TT} control parameters.

\begin{algorithm}
  \caption{\ac{TT}-\ac{IS} estimator}\label{alg:TT_IS}
  \begin{algorithmic}[1]
    \Require Initial state $\bs{x}_0$, observable $g$ and shift $c>0$ (optional), truncated domain $\mathsf{X}_{\bs{n}}$, time step $\Delta t$, final time $T$, \ac{TT} approximation tolerance $\varepsilon_{TT}$ (or/and maximum \ac{TT} rank), overall tolerance $TOL$.
    \Statex \underline{\textbf{Backward run:}}
    \State Represent the observable $g(\bs{x})+c$ as a \ac{TT} tensor on $\mathsf{X}_{\bs{n}}$
    \State Construct the truncated \ac{KBE} operator $\textbf{G}_{\bs{n}}$ according to~\eqref{eq:TT_KBE_matrix}
    \State Solve the implicit Euler systems~\eqref{eq:TT_Euler} in the \ac{TT} format to obtain $\{\widetilde{\textbf{u}}_\eta\}_{\eta=0}^{N}$ with tolerance $\varepsilon_{TT}$
    \State Define the clipped values $\widetilde{u}(\bs{x},t_\eta)$ by~\eqref{eq:u_clip} and controls $\widetilde{\bs{\delta}}(\bs{x},t_\eta)$ by~\eqref{eq:delta_tilde}
    \Statex \underline{\textbf{Forward run:}}
    \State Set $E = \infty$ and use piecewise-constant controls $\widetilde{\bs{\delta}}(\cdot,t)=\widetilde{\bs{\delta}}(\cdot,t_\eta)$ for $t\in[t_\eta,t_{\eta+1})$.
    \While{$E > TOL$}
    \State Simulate an \ac{IS} trajectory from $\bs{x}_0$ with \ac{SSA} using the propensities $\widetilde{\bs{\delta}}$ and compute its likelihood $L^{\widetilde{\bs{\delta}}}(T)$ via~\eqref{eq:likelihood}.
    \State Evaluate $$Y_{\text{IS}} := \left( g(\bs{X}(T)) + c \right) L^{\widetilde{\bs{\delta}}}(T) - c,$$ update the estimator~\eqref{eq:IS_estimator}, and recompute the confidence interval according to~\eqref{eq:IS_error}.
    \EndWhile
    \State Return the \ac{IS} estimator value~\eqref{eq:IS_estimator}.
  \end{algorithmic}
\end{algorithm}

From now on, we assume that observable $g$ is bounded on $\mathsf{X}_{\bs{n}}$ with positive constants $c_g,C_g > 0$:
\begin{equation}
  \label{eq:assumption_g_bounds}
  c_g \leq g(\bs{x}) \leq C_g, \qquad \forall \bs{x} \in \mathsf{X}_{\bs{n}}.
\end{equation}
This assumption is not restrictive since $\mathsf{X}_{\bs{n}}$ is finite, so any observable can be shifted to be strictly positive as in~\eqref{eq:g_shift}.

\subsubsection*{Backward run}
We start with representing the observable $g$ as a \ac{TT} tensor $\textbf{g}$. If $g$ is separable, we can do it by directly setting the cores of \ac{TT} tensor $\textbf{g}$; otherwise, one can use the cross interpolation method \cite{oseledets2010ttcross, fernandez2024learning}. Next, we construct the operator $\textbf{G}_{\bs{n}}$ according to~\eqref{eq:TT_KBE_matrix} using \ac{TT} representations of propensity functions. After applying the implicit Euler method~\eqref{eq:TT_Euler} we obtain a sequence of \ac{TT} tensors $\{\widetilde{\textbf{u}}_\eta \}_{\eta=0}^{N}$ that approximates the value function on the time grid $\{ t_\eta \}_{\eta=0}^{N_t}$.

It is important to note that there is no guarantee that the \ac{TT} approximations $\widetilde{\textbf{u}}_\eta$ will be positive element-wise. Therefore, we clip the value function according to
\begin{equation}
  \label{eq:u_clip}
  \widetilde{u}(\bs{x}, t_\eta) :=
  \begin{cases}
    c_g, & \widetilde{\textbf{u}}_\eta (\bs{i}_{\bs{x}}) < c_g \\
    \widetilde{\textbf{u}}_\eta (\bs{i}_{\bs{x}}), & c_g \leq \widetilde{\textbf{u}}_\eta (\bs{i}_{\bs{x}}) \leq C_g \\
    C_g, & C_g < \widetilde{\textbf{u}}_\eta (\bs{i}_{\bs{x}}) , \\
  \end{cases}
\end{equation}
where $\bs{i}_{\bs{x}}$ is a multi-index of state $\bs{x}$. This clipping naturally follows from~\eqref{eq:value_function_kbe} and~\eqref{eq:assumption_g_bounds}, therefore, it cannot make the \ac{KBE} solution worse. We only apply controls if both $\bs{x}$ and $(\bs{x}+\bs{\nu}_k)$ are in the truncated domain $\mathsf{X}_{\bs{n}}$:
\begin{equation}\label{eq:delta_tilde}
  \widetilde{\delta}_k(\bs{x}, t_\eta) :=
  \begin{cases}
    a_k(\bs{x}) \dfrac{\widetilde{u}(\bs{x}+\bs{\nu}_k, t_\eta)}{\widetilde{u}(\bs{x}, t_\eta)} & \text{ if } \bs{x} \in \mathsf{X}_{\bs{n},k} \\
    a_k(\bs{x}) & \text{ otherwise},
  \end{cases}
\end{equation}
where $\mathsf{X}_{\bs{n},k}:= \{ \bs{x} \in \mathsf{X}_{\bs{n}} : \bs{x} + \bs{\nu}_k \in \mathsf{X}_{\bs{n}} \}$ contains the states $\bs{x}$ such that both $\bs{x}$ and $(\bs{x}+\bs{\nu}_k)$ are in the truncated domain $\mathsf{X}_{\bs{n}}$.

The clipping~\eqref{eq:u_clip} ensures that the likelihood has a finite second moment and the controls~\eqref{eq:delta_tilde} are admissible, that is, satisfy the assumptions of Lemma~\ref{lemma:likelihood} (see \cite{corstanje2025guided} for details).
Note that only $\{ \widetilde{\textbf{u}}_\eta \}_{\eta=0}^{N_t}$ are stored in the \ac{TT} format, values of $\widetilde{u}$ and $\widetilde{\delta}_1,\dots, \widetilde{\delta}_K$ are computed on demand using the corresponding elements of $\widetilde{\textbf{u}}_\eta$ obtained via~\eqref{eq:TT_decomposition}.

\subsubsection*{Forward run}
Since the \ac{IS} propensities $\{ \widetilde{\delta}_k \}_{k=1}^K$ are time-dependent, the exact simulation of $\boldsymbol{X}$ under the \ac{IS} measure $\mathbb{Q}^{\widetilde{\bs{\delta}}}$ can be challenging. In practice, we only have access to approximations $\{ \widetilde{\delta}_k(\cdot, t_\eta) \}_{k=1}^{K}$ at grid nodes $t_\eta = \eta\Delta t$ and therefore have freedom to choose an interpolation method with respect to time. To make the forward simulation as simple as possible, we set $\widetilde{\delta}_k(\cdot, t) := \widetilde{\delta}_k(\cdot, t_\eta)$ for $t \in [t_\eta, t_{\eta+1})$. In this case we can sequentially apply the classical \ac{SSA} algorithm \cite{Gillespie1977SSA} to evolve the process in each interval $[t_\eta, t_{\eta+1})$. The \ac{SSA} samples exponential waiting times between jumps and one uniform random variable per jump to choose which reaction to fire. Note that if the next reaction time exceeds $t_{\eta+1}$, the current state is retained, and the likelihood is updated without reactions up to $t_{\eta+1}$. The simulation then proceeds over the next time interval.

This piecewise \ac{SSA} strategy allows us to simulate the process $\boldsymbol{X}$ under $\mathbb{Q}^{\widetilde{\bs{\delta}}}$ exactly and thus guarantees that the \ac{IS} estimator remains unbiased (likelihood~\eqref{eq:likelihood} is also computed exactly for the same $\widetilde{\bs{\delta}}$). The time discretization therefore affects only how close the resulting measure is to the zero-variance measure; it does not bias the estimator as long as the forward sampler and likelihood are exact for the same piecewise-constant propensities.


\subsection{Computational Cost}
The computational cost of Algorithm~\ref{alg:TT_IS} is
\begin{equation}
  \label{eq:cost_total}
  W = W_{\text{KBE}} + W_{\text{IS}},
\end{equation}
where $W_{\text{KBE}}$ is the cost of solving the \ac{KBE} (backward run) and $W_{\text{IS}}$ is the cost of the \ac{IS} simulation (forward run). Note that both of these parts can be parallelized, but the \ac{IS} part can only be executed after the \ac{KBE} is solved.

The term $W_{\text{KBE}}$ depends on the upper bounds for the state space truncation $\bs{n} = (n_1,\dots,n_d)$, the number of time steps $N_t=T/\Delta t$ for the Euler scheme~\eqref{eq:TT_Euler}, and the chosen \ac{TT} ranks:
\begin{equation}\label{eq:work_KBE}
    W_{\text{KBE}} \propto N_t  N_{\text{sw}} d \left(n R_{\textbf{u}}^3 R_{\textbf{G}} +  n^2 R_{\textbf{u}}^2 R_{\textbf{G}}^2 \right), 
\end{equation}
where $n = \max(n_1,\dots,n_d)$, $N_{\text{sw}}$ is the number of \ac{AMEN} sweeps, $R_{\textbf{G}}$ and $R_{\textbf{u}}$ are the maximum \ac{TT} ranks for approximating the operator $\textbf{G}_{\bs{n}}$ and tensors $\{ \widetilde{\textbf{u}}_{\eta} \}_{\eta=0}^{N_t}$ correspondingly.

The \ac{IS} cost depends on the sampling cost and the sample size. The latter is directly linked to the required relative tolerance $\text{TOL}$ according to~\eqref{eq:IS_error}. Assuming each sample takes the same computational time, we obtain
\begin{equation}
  \label{eq:work_IS}
  W_{\text{IS}} = W_{\text{s}} \frac{\hat{\sigma}^2_{\text{IS}}}{p^2 \text{TOL}^2} C_{1-\alpha}^2 ,
\end{equation}
where $\hat{\sigma}^2_{\text{IS}}$ is the estimated variance (under \ac{IS} measure), $W_{\text{s}}$ is the cost of simulating one \ac{IS} trajectory, and $\alpha$ is the required confidence level. Note that $W_s$ depends on the \ac{TT} ranks, since the simulation requires computing elements of the tensors $\widetilde{\textbf{u}}_{\eta}$ after each reaction.

\subsection{Error Analysis}\label{subsec:error_analysis}
As we discussed in Section~\ref{subsec:IS}, the error of the \ac{IS} estimator only depends on the variance and the sample size $M$. For observable functions satisfying~\eqref{eq:assumption_g_bounds}, there exists an optimal control $\bs{\delta}^{\ast}$ and corresponding measure $\mathbb{Q}^{\bs{\delta}^{\ast}}$ such that $\VarQstar{g(\bs{X}(T)) L^{\bs{\delta}^{\ast}}(T)}=0$ according to~\eqref{eq:zero_var2}. The optimal propensities $\bs{\delta}^{\ast}$ are given by \eqref{eq:KBE_delta} and depend on the \ac{KBE} value function $u(\bs{x},t)$. In practice, we only have access to approximation $\widetilde{u}(\bs{x}, t)$, which induces a near-optimal control $\widetilde{\bs{\delta}}$ and measure $\mathbb{Q}^{\widetilde{\bs{\delta}}}$. The following result connects the error $\varepsilon$ of approximation $\widetilde{u}$ with the variance of the \ac{IS} estimator.

\begin{theorem}\label{th:error_var}
    Let $u$ be the solution of \ac{KBE}~\eqref{eq:KBE} and $\widetilde{u}$ be its approximation with accuracy $\varepsilon$: 
    \begin{equation}\label{eq:u_error}
      \sup_{t\in[0,T]}\sup_{\bs{x} \in \mathsf{X}_{\bs{n}}} \abs{\widetilde{u}(\bs{x},t) - u(\bs{x},t)} \leq \varepsilon,
    \end{equation}
    where the truncation $\mathsf{X}_{\bs{n}}$ is such that 
    \begin{equation}\label{eq:u_decay}
        \max_{k=1,\dots,K} \sup_{t\in[0,T]} \sup_{ \bs{x} \not\in \mathsf{X}_{\bs{n},k} }  \abs{ u(\bs{x}+\bs{\nu}_k,t) - u(\bs{x},t) } \leq \varepsilon.
    \end{equation}
    Assume the observable $g$ and $\widetilde{u}$ are bounded: $c_g \leq g \leq C_g$, $c_g \leq \widetilde{u} \leq C_g$ with positive $c_g,C_g$. Moreover, assume 
    \begin{equation}\label{eq:assumption_a_bounded}
      C_a := \sup_{\bs{x} \in \mathsf{X}} \sum_{k=1}^{K} a_k(\bs{x}) < \infty.
    \end{equation}
    Then, the corresponding near-optimal control $\widetilde{\bs{\delta}}$~\eqref{eq:delta_tilde} leads to
    \begin{equation}\label{eq:variance_bound}
      \text{Var}_{\mathbb{Q}^{\widetilde\delta}} \left[g(\boldsymbol{X}(T)) L^{\widetilde\delta}(T)\right]
      \leq 
      C_{\text{var}} \, \varepsilon^2, 
    \end{equation}
  with constant $C_{\text{var}}$ depending on $c_g,C_g,C_a$ and the final time $T$.
\end{theorem}
\begin{proof}
    The proof is given in Appendix~\ref{appendix:error}.
\end{proof}

Note that assumption~\eqref{eq:assumption_a_bounded} does not hold for mass action propensities on infinite state spaces. However, one can still expect $O(\varepsilon^2)$ variance if the model is non-explosive (see Section~\ref{subsec:transcription_example}).

The accuracy $\varepsilon$ in~\eqref{eq:u_error} for Algorithm~\ref{alg:TT_IS} consists of three components:
\begin{itemize}
    \item Truncation error, determined by the upper bounds $\bs{n} = (n_1,\dots,n_d)$ for each species; 
    \item Time discretization error, determined by $\Delta t$. For  the Euler scheme and piecewise constant interpolation, this error is  $O(\Delta t)$; 
    \item \ac{TT} approximation error, determined by the TT ranks $\bs{R}$.  
\end{itemize}
The error~\eqref{eq:u_error} assumes that the combination of all three errors is bounded by $\varepsilon$. One may use a standard triangle inequality to split these errors and control them separately.


\section{Numerical Examples}\label{sec:4_Numerics}
All results in this section were obtained using  TT-Toolbox \cite{ttpy} for the backward solver and Numba compilation \cite{lam2015numba} for forward simulation. CPU times were measured on an Apple M3 Max processor (parallel execution across its ten performance cores). The source code is available at \\ \noindent \url{https://github.com/maksimchup/TT-IS-for-Stochastic-Reaction-Networks}.

\subsection{Michaelis-Menten Model}
Consider the Michaelis-Menten enzymatic model \cite{rao2003stochastic} describing the dynamics of enzyme $E$, substrate $S$, enzyme-substrate complex $C$, and product $P$ via reactions
$$
    E + S \xrightleftharpoons[\theta_2]{\theta_1} C, \quad C \xrightarrow{\theta_3} P + E.
$$
The reaction rates are $\theta_1=0.001, \theta_2=0.005, \theta_3=0.01$, the propensity functions are given by the mass-action law~\eqref{eq:mass_action}. Let $(X_1,X_2,X_3,X_4)$ be the copy numbers of $(E,S,C,P)$ correspondingly, then
\begin{equation}\label{eq:mm_model_propensities}    
    a_1(\bs{x}) = \theta_1 x_1 x_2, \quad  a_2(\bs{x}) = \theta_2 x_3, \quad a_3(\bs{x}) = \theta_3 x_3.
\end{equation}
The initial state is $\bs{x}_0 = \left( 100, 100, 0, 0 \right)^{\top}$ and the final time is $T=1$.

The aim is to estimate a probability of observing $\bs{X}(T)$ in the set $\mathcal{B} := \{ \bs{x} : x_3 > 22.5 \}$:  
$$
    p_{\mathcal{B}} := \Prob{\bs{X}(T) \in \mathcal{B}}.
$$ 
The model structure guarantees that the state space is finite; for our choice of $\bs{x}_0$, the state space is $\mathsf{X} = \{ \bs{x} \in \mathbb{N}_0^4 : x_i < 101, i=1,\dots,4 \}$. For the sake of simplicity, we will not truncate it and use $\mathsf{X}_{\bs{n}} = \mathsf{X}$.

One can show that most states in $\mathsf{X}$ are unreachable due to the conservation laws imposed by the Michaelis-Menten model: $x_1+x_3=100$ and $x_2+x_3+x_4=100$.
We do not explicitly exploit these constraints but expect the low-rank solution to emerge naturally from this intrinsic structure.

For the \ac{TT}-\ac{IS}, we define the observable function $g(\bs{x}) = \indicset{\mathcal{B}}(\bs{x})$ and use shift $c = 10^{-8}$ to derive controls according to Remark~\ref{remark:shift_indic}. That is, we estimate the mean of
\begin{equation}\label{eq:IS_shifted_estimator}
    Y_{\text{IS}} := \left( g(\bs{X}(T)) + c \right) L^{\widetilde{\bs{\delta}}}(T) - c.
\end{equation}
The \ac{IS} scheme is unbiased, but some samples of $Y_{\text{IS}}$ can be negative due to the outer shift by $-c$ (see Figure~\ref{fig:regulated_transcription_plots}~(b)). If one needs to keep all samples non-negative, it is possible to use non-shifted $g$ for the forward run; however, such an \ac{IS} a scheme would not have the zero variance property~\eqref{eq:zero_var2}, as the controls are estimated for another observable $g_c$.

For the backward run, we apply the implicit Euler method~\eqref{eq:TT_Euler} with a uniform time grid with $N_t = 128$ and the \ac{AMEN} algorithm \cite{dolgov2014alternating} for solving linear systems with target tolerance $\varepsilon_{TT} = 10^{-14}$ and maximum rank $10$. For the forward run, we use \ac{SSA} with piecewise constant \ac{IS} propensities obtained by a trivial interpolation $\widetilde{\boldsymbol{\delta}}(\cdot, t) := \widetilde{\boldsymbol{\delta}}(\cdot, t_\eta)$ for $t \in [t_\eta, t_{\eta+1})$. 

\begin{figure}[ht]
    \centering
    \includegraphics[width=0.6\textwidth]{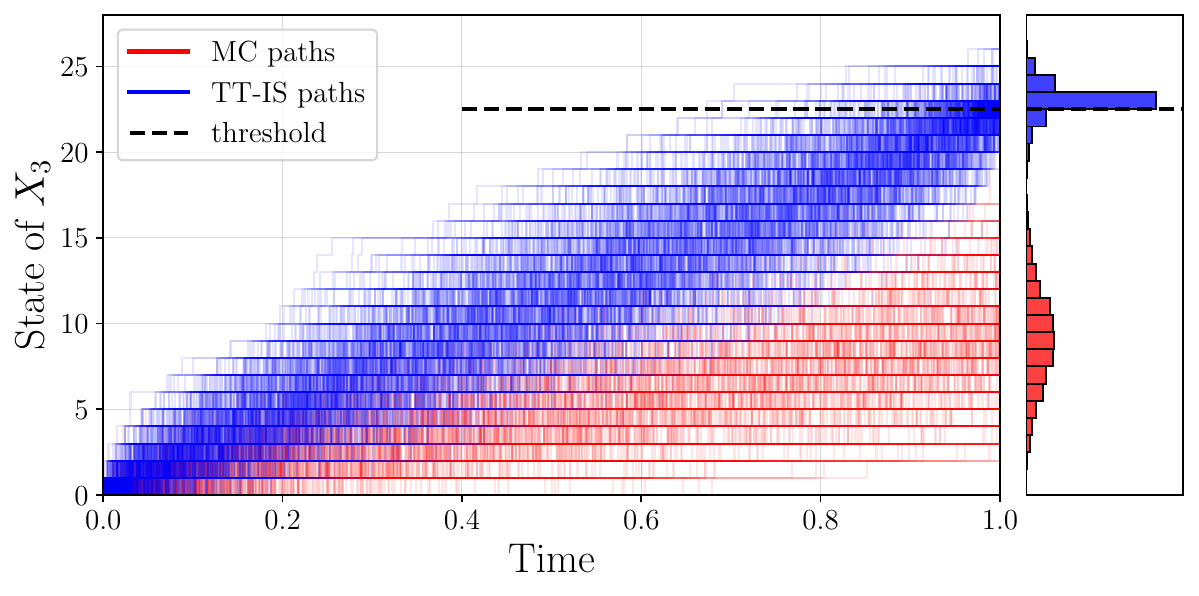}
    \caption{Sample paths of the number of complex molecules (Michaelis-Menten example) under the original measure $\mathbb{P}$ and the near-optimal \ac{IS} measure $\mathbb{Q}$, and their histograms at the final time.}
    \label{fig:michaelis_menten_paths}
\end{figure}

\begin{figure}[ht]
    \centering
    \includegraphics[width=1.0\textwidth]{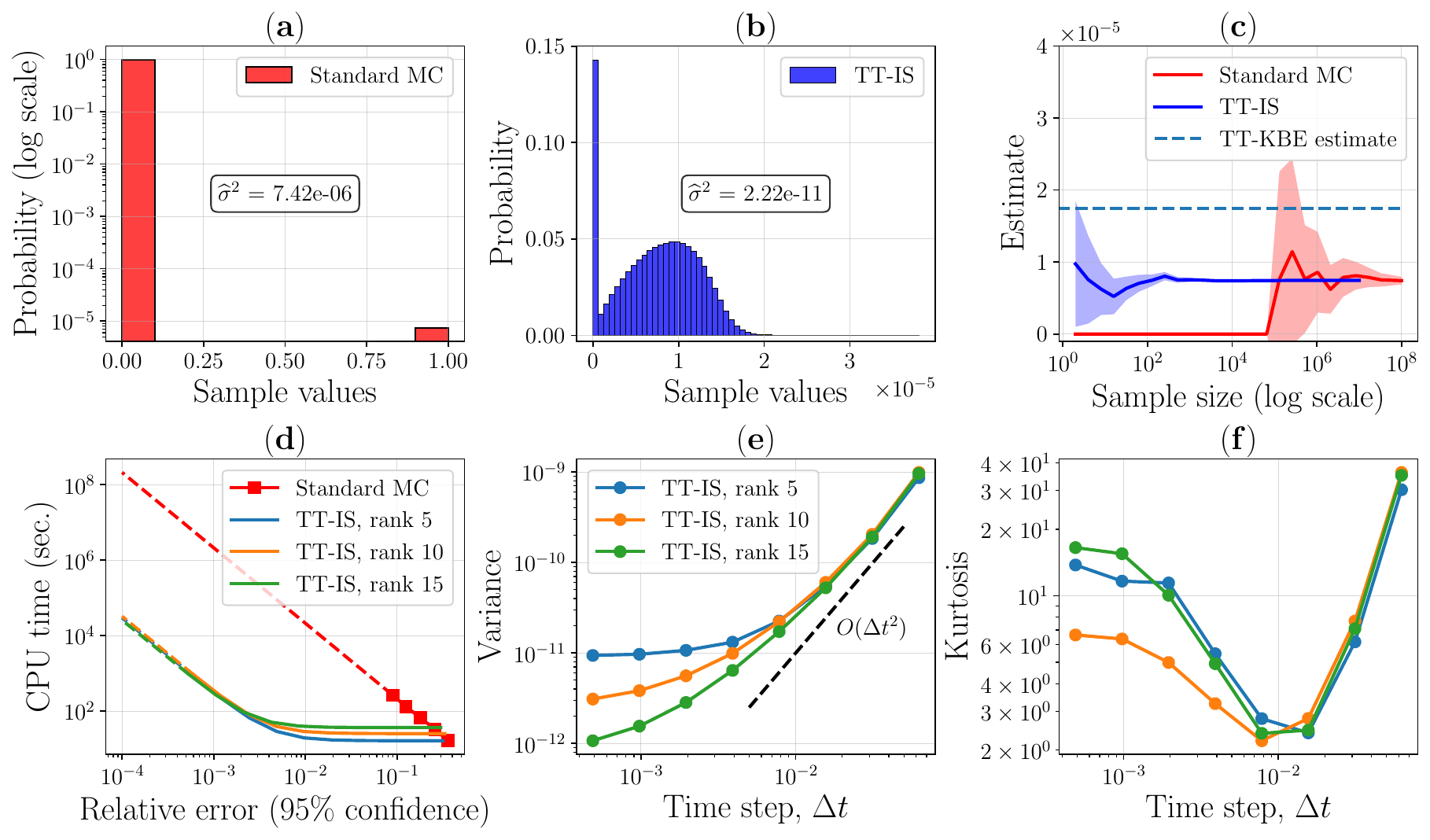}
    \caption{Numerical results for the Michaelis-Menten example (four-dimensional). (a)--(b)~Histograms of samples for the standard \ac{MC} (\ac{SSA}) and proposed \ac{TT}-\ac{IS} with $\Delta t = 2^{-7}$ and rank $10$. (c)~Comparison of estimator values (solid lines) and their 95\% confidence intervals (shaded areas) for \ac{MC} and \ac{TT}-\ac{IS} $\Delta t = 2^{-7}$ and rank $10$, the dashed line shows \ac{TT}-\ac{KBE} estimation (from the backward run only). (d)~CPU time required to achieve different tolerance levels for $\Delta t = 2^{-7}$; dashed lines show extrapolation based on $O(\text{TOL}^{-2})$ rate. (e)--(f)~Variance and kurtosis estimated with  $10^5$ \ac{TT}-\ac{IS} samples for different time steps and maximum rank.}
    \label{fig:michaelis_menten_plots}
\end{figure}

The near-optimal \ac{IS} measure gradually shifts the trajectories towards the target set $\mathcal{B} = \{\bs{x} \in \mathsf{X} : x_3 > 22.5 \}$, as shown in Figure~\ref{fig:michaelis_menten_paths}. This makes the event $\{ \bs{X}(T) \in \mathcal{B} \}$ much more likely under $\mathbb{Q}^{\widetilde{\bs{\delta}}}$, while also keeping the variance of the likelihood $L(T)$ small.

The first simulation (Figures~\ref{fig:michaelis_menten_plots}~(a)-(c)) is performed with maximum rank $10$ and $\Delta t = 2^{-7}$. Most of the \ac{TT}-\ac{IS} samples have non-zero values. The variance was reduced by a factor $\approx 3.3 \cdot 10^5$, resulting in much smaller estimation error for the same sample sizes. The Figure~\ref{fig:michaelis_menten_plots}~(c) also shows that the \ac{TT}-\ac{KBE} estimator 
$$
    \widetilde{p}_{\text{KBE}} := \widetilde{\bs{u}}_0(\bs{i}_{\bs{x}_0})-c
$$ 
obtained from the backward run (and shifted back accordingly) significantly overestimates the quantity of interest. The \ac{IS} step (forward run) is required to obtain a valid and reliable estimate.

Figure~\ref{fig:michaelis_menten_plots}~(d) compares the computational time of standard \ac{SSA} and \ac{TT}-\ac{IS} for $\Delta t = 2^{-7}$. We observe that our method  leads to a significant speedup compared to standard \ac{MC}, especially for smaller tolerances. For relative tolerance $<10^{-2}$, the \ac{IS} sample size  is small and the backward run cost $W_{\text{KBE}}$ dominates. For smaller tolerances, the cost grows as $O(\text{TOL}^{-2})$, the simulation cost dominates. Larger rank makes the backward run more expensive; for this example, it leads to more efficient forward simulation due to smaller variance.

Figures~\ref{fig:michaelis_menten_plots}~(e)-(f) show the variance and kurtosis of \ac{IS} samples for different $\Delta t$ and maximum rank. The variance decreases as $O(\Delta t^2)$ before the \ac{TT} approximation error starts to dominate. This is consistent with Theorem~\ref{th:error_var}, as the time discretization error is $O(\Delta t)$.

For small time steps, we observe the variance plateaus whose levels depend on the maximum rank. We also observe that kurtosis is relatively stable, making the variance estimator (and therefore the statistical error estimate) reliable even for small sample sizes.

\subsection{Regulated Transcription Model}\label{subsec:transcription_example}
Consider the Goutsias's transcription model \cite{Goutsias2005TranscriptionModel} which has six species: (1) protein monomer($\text{M}$); (2) transcription factor ($\text{D}$); (3) mRNA ($\text{RNA}$); (4) unbound DNA ($\text{DNA}$); (5) DNA bound at one site ($\text{DNA}_{\text{D}}$); (6) DNA bound at two sites ($\text{DNA}_{2\text{D}}$). These species interact through the following reactions:
\begin{small}
\begin{alignat*}{3}
    \text{RNA} &\xrightarrow{\theta_1} \text{RNA} + \text{M},
    &\qquad \text{M} &\xrightarrow{\theta_2} \varnothing,\\
    \text{DNA}_{\text{D}} &\xrightarrow{\theta_3} \text{RNA} + \text{DNA}_{\text{D}},
    &\qquad \text{RNA} &\xrightarrow{\theta_4} \varnothing,\\
    \text{DNA} + \text{D} &\xrightarrow{\theta_5} \text{DNA}_{\text{D}},
    &\qquad \text{DNA}_{\text{D}} &\xrightarrow{\theta_6} \text{DNA}+\text{D},\\
    \text{DNA}_{\text{D}}+\text{D} &\xrightarrow{\theta_7} \text{DNA}_{2\text{D}},
    &\qquad \text{DNA}_{2\text{D}} &\xrightarrow{\theta_8} \text{DNA}_{\text{D}} + \text{D},\\
    2\text{M} &\xrightarrow{\theta_9} \text{D},
    &\qquad \text{D} &\xrightarrow{\theta_{10}} 2\text{M},
\end{alignat*}
\end{small}
with $(\theta_1,\ldots,\theta_{10}) = (0.043, 0.0007, 0.0715, 0.0039, 0.0199, 0.479, 0.000199, 8.77\times10^{-12}, 0.083, 0.5)$. The propensity functions are given by the mass action law~\eqref{eq:mass_action}. As the initial state, we use $\bs{x}_0 = (2,6,0,0,2,0)$, and the final time is $T=1$. We aim to estimate the rare event probability corresponding to the set $\mathcal{B} = \{ \bs{x} : x_2 = 0 \}$:
$$
    p_{\mathcal{B}} = \Prob{\text{D}(T)=0}.
$$
Similar to~\eqref{eq:IS_shifted_estimator}, we estimate the rare event probability with shift $c = 10^{-4}$.

\begin{figure}[ht]
    \centering
    \includegraphics[width=1.0\textwidth]{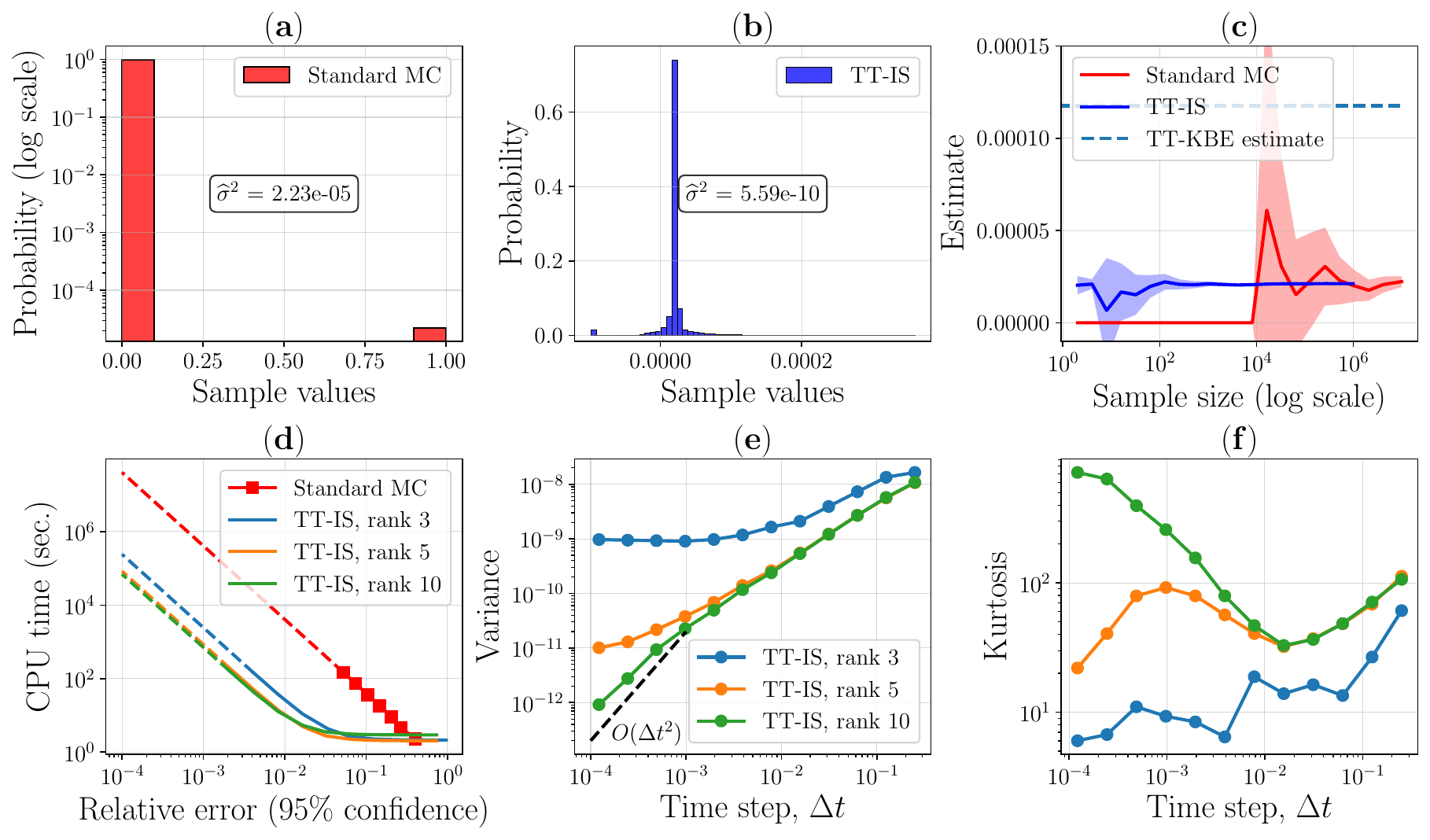}
    \caption{Numerical results for the regulated transcription model (six-dimensional). (a)--(b)~Histograms of samples for the standard \ac{MC} (\ac{SSA}) and proposed \ac{TT}-\ac{IS} with $\Delta t = 2^{-6}$ and rank $5$. (c)~Comparison of estimator values (solid lines) and their 95\% confidence intervals (shaded areas) for \ac{MC} and \ac{TT}-\ac{IS} $\Delta t = 2^{-6}$ and rank $5$, the dashed line shows \ac{TT}-\ac{KBE} estimation (from the backward run only). (d)~CPU time required to achieve different tolerance levels for $\Delta t = 2^{-6}$; dashed lines show extrapolation based on $O(\text{TOL}^{-2})$ rate. (e)--(f)~Variance and kurtosis estimated with  $10^5$ \ac{TT}-\ac{IS} samples for different time steps and maximum rank.}
    \label{fig:regulated_transcription_plots}
\end{figure}

The first simulation (Figures~\ref{fig:regulated_transcription_plots}~(a)-(c)) is performed with maximum rank $5$ and $\Delta t = 2^{-6}$. Since the shift $c$ is much larger than the estimated quantity, we observe a significant amount of negative samples for the \ac{IS}; nevertheless, the mean value is consistent with the \ac{MC} estimate. The variance was reduced by a factor $\approx 4 \cdot 10^4$. We observe that, for this example, the \ac{TT}-\ac{KBE} estimator $\widetilde{p}_{\text{KBE}}$ also overestimates the quantity of interest. 

Figure~\ref{fig:regulated_transcription_plots}~(d) compares the computational time of standard \ac{SSA} and \ac{TT}-\ac{IS} for $\Delta t= 2^{-6}$. We observe that our method  leads to a significant speedup compared to standard \ac{MC}, especially for smaller tolerances. Note that increasing the maximum rank from 5 to 10 leads to the less efficient \ac{IS} simulation, as the additional variance reduction does not cover the increased cost of evaluating controls for simulation.

Figures~\ref{fig:regulated_transcription_plots}~(e)-(f) show the variance and kurtosis of \ac{IS} samples for different $\Delta t$ and maximum rank. The variance decreases before the \ac{TT} approximation error starts to dominate for ranks 3 and 5. Despite the unbounded propensities $a_k$, we still observe $O(\Delta t^2)$ variance decay for small $\Delta t$ with rank 10. We relate a slower decay for large $\Delta t$ to larger \ac{TT} errors when solving linear systems.

We also observe that kurtosis grows as the \ac{KBE} discretization becomes more accurate for rank 10; this can make the variance estimator unreliable for small sample sizes.

\subsection{Linear Chain SIRS Model}
The SIRS model is an epidemic model that assigns each individual to one of three groups: Susceptible ($\text{S}$), Infected ($\text{I}$), and Recovered ($\text{R}$). Unlike the classical SIR model, recovered individuals gradually lose their immunity and return to the susceptible pool, allowing the disease to persist or recur in waves. We consider a linear chain network; each $i$-th individual can contact only with its immediate neighbors $i\pm 1$. The reactions are as follows:
\begin{align*}
    \text{recovery:}        &\quad \text{I}_i \xrightarrow{\theta_{\text{rec}}} \text{R}_i, & i &= 1,\dots,d, \\
    \text{infection from left:}       &\quad \text{S}_i + \text{I}_{i-1} \xrightarrow{\theta_{\text{inf}}} \text{I}_i + \text{I}_{i-1}, & i &= 2,\dots,d, \\
    \text{infection from right:}       &\quad \text{S}_i + \text{I}_{i+1} \xrightarrow{\theta_{\text{inf}}} \text{I}_i + \text{I}_{i+1}, & i &= 1,\dots,d-1, \\
    \text{waning immunity:} &\quad \text{R}_i \xrightarrow{\theta_{\text{wan}}} \text{S}_i, & i &= 1,\dots,d.
\end{align*}

The state of the network is $\bs{x} = (x_1, \dots, x_d)$, with each $x_i \in \{ 0, 1, 2 \}$ encoding $\{ \text{S}_i, \text{I}_i, \text{R}_i \}$ for the $i$-th individual. The propensities are given by
\begin{align*}
a_k(\bs{x}) =
\begin{cases}
    \theta_{\text{rec}} \indic{x_i = 1}, & k = 1,\dots, d \\
    \theta_{\text{inf}} \indic{x_i = 0, x_{i-1} = 1}, & k = d+1,\dots, 2d-1 \\
    \theta_{\text{inf}} \indic{x_i = 0, x_{i+1} = 1}, & k = 2d,\dots, 3d-2 \\
    \theta_{\text{wan}} \indic{x_i = 2}, & k = 3d-1,\dots, 4d-2. \\
\end{cases}
\end{align*}
with rates $\theta_{\text{rec}} = 0.5$, $\theta_{\text{inf}} = 1.0$, $\theta_{\text{wan}} = 5.0$.

We use $d=15$ and set the initial state to $\bs{x}_0 = (1, 1, \dots, 1)$, that is, all individuals in the network are infected, and estimate the probability of observing no infected individuals at the final time $T=1$:
$$
    p_{\mathcal{B}} = \Prob{X_1(T) \neq 1, X_2(T) \neq 1, \dots, X_d(T) \neq 1}.
$$
Similar to~\eqref{eq:IS_shifted_estimator}, we estimate the rare event probability with shift $c = 10^{-8}$.

\begin{figure}[ht]
    \centering
    \includegraphics[width=1.0\textwidth]{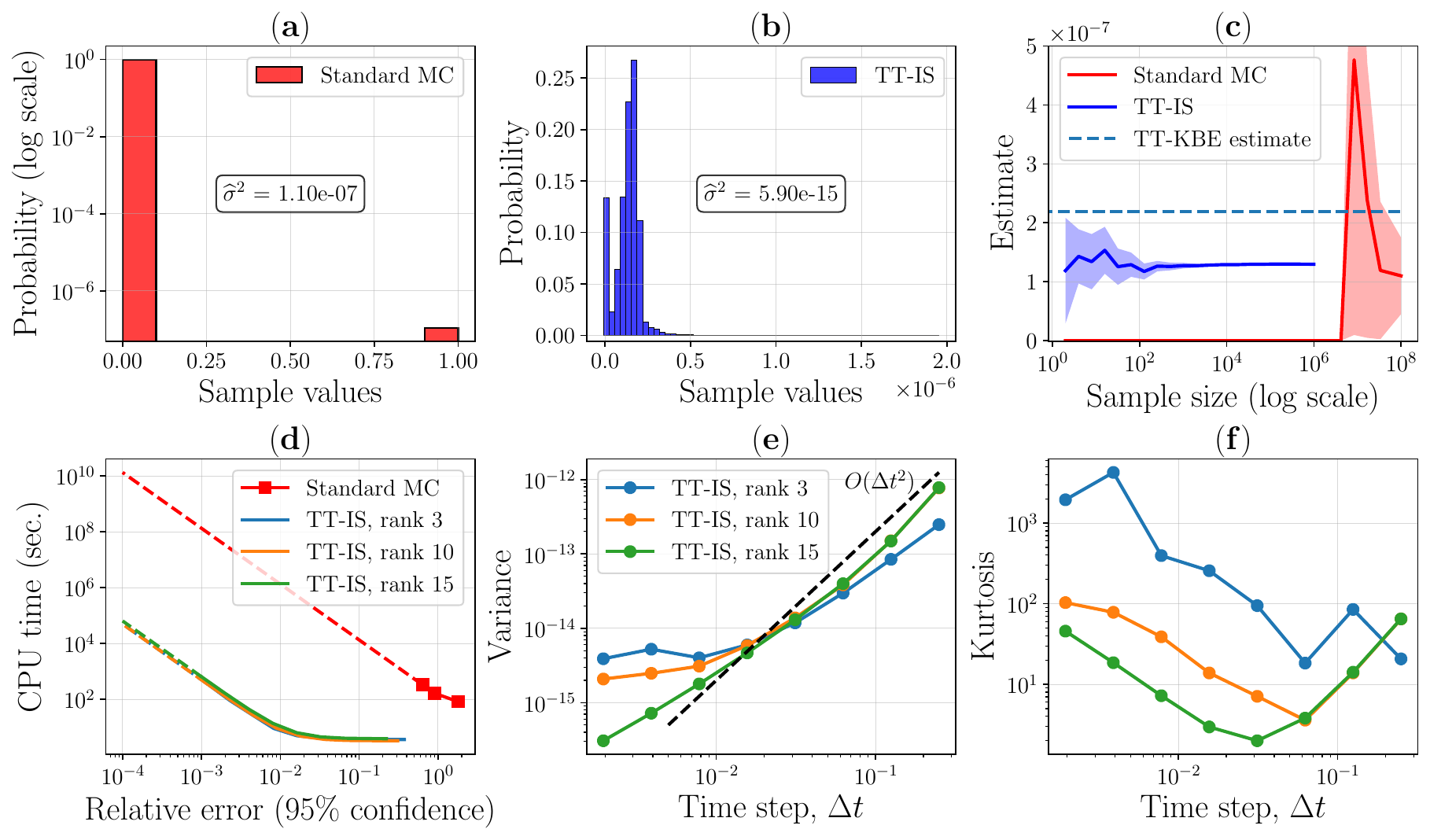}
    \caption{Numerical results for the SIRS model (15-dimensional). (a)--(b)~Histograms of samples for the standard \ac{MC} (\ac{SSA}) and proposed \ac{TT}-\ac{IS} with $\Delta t = 2^{-6}$ and rank $10$. (c)~Comparison of estimator values (solid lines) and their 95\% confidence intervals (shaded areas) for \ac{MC} and \ac{TT}-\ac{IS} $\Delta t = 2^{-6}$ and rank $10$, the dashed line shows \ac{TT}-\ac{KBE} estimation (from the backward run only). (d)~CPU time required to achieve different tolerance levels for $\Delta t = 2^{-6}$; dashed lines show extrapolation based on $O(\text{TOL}^{-2})$ rate. (e)--(f)~Variance and kurtosis estimated with  $10^5$ \ac{TT}-\ac{IS} samples for different time steps and maximum rank.}
    \label{fig:sirs_plots}
\end{figure}

The first simulation (Figures~\ref{fig:sirs_plots}~(a)-(c)) is performed with maximum rank $10$ and $\Delta t = 2^{-6}$. The standard~\ac{SSA} with the sample size $M = 10^8$ produced only one sample with the target event. In contrast, most of the \ac{TT}-\ac{IS} samples have non-zero values. The variance was reduced by a factor $\approx 1.8 \cdot 10^7$. We should note a heavy tail in the \ac{TT}-\ac{IS} histogram (Figure~\ref{fig:sirs_plots}~(b)), which may make the variance estimator unstable for small sample sizes.

Figure~\ref{fig:sirs_plots}~(d) compares the computational time of standard \ac{SSA} and \ac{TT}-\ac{IS} indicating a significant advantage of the proposed method. Figures~\ref{fig:sirs_plots}~(e)-(f) show the variance and kurtosis of \ac{IS} samples for different $\Delta t$ and maximum ranks. With a smaller time step, the kurtosis grows significantly, especially for small ranks. One could consider using more advanced estimators and convergence criteria for such heavy-tailed distributions \cite{lugosi2019mean}.

\section{Conclusion}\label{sec:5_Conclusion}
We proposed a \ac{TT}-\ac{IS} method for estimating rare event probabilities for high-dimensional \acp{SRN}. The main idea is to apply the \ac{TT} methods not to approximate the probability directly, but to approximate the value function that defines an efficient change of measure for \ac{IS}. This separates the deterministic approximation error from the statistical estimator: once the approximate propensities are fixed, forward trajectories are simulated with the corresponding likelihood ratio, and the resulting \ac{IS} estimator remains unbiased.

The theoretical part of the paper connects several viewpoints on \ac{IS} simulation. We formulated the change of measure in continuous time through controlled propensities, derived the associated \ac{HJB} equation, and showed that its square-root transformation satisfies the \ac{KBE}. This establishes the a connection between the \ac{SOC} formulation of optimal \ac{IS} with Doob's h-transform. We then utilized this structure to construct near-optimal controls from a \ac{TT} approximation of the \ac{KBE} solution on a truncated state space. The error analysis shows how approximation error of this deterministic step propagates to the variance of the resulting \ac{IS} estimator.

The numerical experiments illustrate the practical benefit of this construction. For all the examples, the proposed change of measure makes the rare event substantially more frequent under the sampling measure and reduces the estimator variance by several orders of magnitude. Despite additional computational cost from \ac{TT} approximation, our algorithm shows a significant speedup in comparison to the standard \ac{MC} method.

Several limitations remain. First, the method relies on a finite truncation of the state space and on a boundary approximation for the \ac{KBE}; if important trajectories frequently leave the truncated domain, the quality of the controls and the variance bound deteriorate. 

Second, the efficiency depends on whether the value function admits a moderate-rank \ac{TT} approximation. Strongly coupled systems or very sharp rare-event sets may require large ranks, making the algorithm expensive. Third, the current implementation uses a uniform time grid with a first-order \ac{ODE} solver and piecewise-constant interpolation.

Possible extensions include state-space \ac{KBE} approximation with higher-order schemes \cite{ion2021tensor, dolgov2015simultaneous} and improved interpolation of time-dependent controls during the forward simulation. This would require computing integrals of time-dependent controls for the modified next reaction methods \cite[Section 5]{Anderson2007ModifiedNextReaction} or using approximating sampling methods (such as \ac{TL}) and controlling simulation bias. 

Another important direction is to extend the \ac{SOC}-\ac{IS} framework to time-dependent rare events, such as the process hitting $\mathcal{B}$ before the final time: $\{\inf \{ t : \bs{X}(t) \in \mathcal{B} \} \leq T\}$. This would require augmenting the state space with a time-dependent indicator of the hitting event or reformulating the cost functional. Moreover, one could consider adding regularization to the cost functional to control kurtosis growth.

Finally, it is worth exploring the applicability in Bayesian inverse problems with partial, discrete-time observations with or without noise. Our algorithm can be employed for estimating the (log) likelihood of the observed data points. The \ac{TT}-\ac{IS} can potentially reduce the required sample size in the approximate Bayesian computation method and pseudo-marginal techniques \cite{warne2020practical}.

    \vspace{0.5cm}
    \textbf{Acknowledgments} 
    We thank Sophia M\"{u}nker (RWTH Aachen University) for fruitful discussions during the early stages of this work and Alexander Litvinenko (RWTH Aachen University) for valuable consultations on tensor approximations.

    \textbf{Author Contributions} 
    All authors contributed to the conceptualization of the manuscript. M.C. wrote the main manuscript text, obtained the numerical results, and created the figures. C.B., and R.T. provided continuous feedback during the development process. All authors have reviewed and agreed on the final version of the manuscript.
    
    \textbf{Funding} 
    This publication is based upon work supported by the King Abdullah University of Science and Technology (KAUST) Office of Sponsored Research (OSR). This work received funding from the Alexander von Humboldt Foundation through a Humboldt Professorship.
    
    \textbf{Use of artificial intelligence} 
    AI assistance was used to improve writing clarity and presentation and to help identify relevant references. The authors take responsibility for the mathematical content, numerical results, and arguments.

    {\small
    \bibliographystyle{plain}
    \bibliography{main} 
    }

    \newpage
    \appendix

\section{Proof of Lemma~\ref{lemma:likelihood}}
\label{appendix:proof_likelihood}
We first derive an inverse likelihood process, denoted by $Z^{\bs{\delta}}$, for the change of measure corresponding to changing propensities from $(\delta_1, \dots, \delta_K)$ to $(a_1,\dots,a_K)$, that is, $Z^{\bs{\delta}}(t) = \left. \frac{\diff \mathbb{Q}^{\bs{\delta}}}{\diff \mathbb{P}} \right|_{\mathcal{F}_t}$. The infinitesimal innovation of $Z^{\bs{\delta}}$ at time $t$ is given by
\begin{equation}\label{eq:lik_dt}
  Z^{\bs{\delta}}(t) =
  \begin{dcases}
    Z^{\bs{\delta}}(t^-) \cdot \frac{\delta_k(\bs{X}(t^-),t^-)}{a_k(\bs{X}(t^-))}, & \text{ if reaction $k$ fired}, \\
    Z^{\bs{\delta}}(t^-) \cdot \left( 1- \sum_{k=1}^{K} \left[\delta_k(\bs{X}(t),t) - a_k(\bs{X}(t)) \right] \diff t \right) , & \text{ if no reactions fired},
  \end{dcases}
\end{equation}
here $Z^{\bs{\delta}}(t^-)$ is the left limit of $Z^{\bs{\delta}}$. We require~\eqref{eq:assumption_delta_eqv_a} for $Z^{\bs{\delta}}(t)$ to be well-defined with convention $\frac{0}{0}=1$. Equation~\eqref{eq:lik_dt} leads to a stochastic differential equation for the likelihood:
\begin{equation}\label{eq:lik_SDE}
  \begin{aligned}
    \frac{\diff Z^{\bs{\delta}}(t)}{Z^{\bs{\delta}}(t^-)} &= \sum_{k=1}^{K} \left( \frac{\delta_k(\bs{X}(t^-),t^-)}{a_k(\bs{X}(t^-))} - 1 \right)  \diff N_k(t) - \sum_{k=1}^{K} \left[ \delta_k(\bs{X}(t),t) - a_k(\bs{X}(t)) \right]  \diff t \\
    &= \sum_{k=1}^{K} \left( \frac{\delta_k(\bs{X}(t^-),t^-)}{a_k(\bs{X}(t^-))} - 1 \right)  \diff M_k(t)
  \end{aligned}
\end{equation}
with a compensated process $M_k(t) := N_k(t) - \int_0^t a_k(\bs{X}(s))  \diff s$. Since all $M_k$ are $\mathbb{P}$ martingales, the equation~\eqref{eq:lik_SDE} with the initial condition $Z^{\bs{\delta}}(0)=1$ has a unique solution given by the stochastic exponential \cite{doleans1970quelques}:
\begin{equation}
  Z^{\bs{\delta}}(t)  = \prod_{k=1}^{K} \left[\exp \left( - \int_{0}^{t} \left[ \delta_k(\bs{X}(s),s) - a_k(\bs{X}(s)) \right]  \diff s \right) \prod_{\tau \in \mathcal{T}_k(t)} \left(\frac{\delta_k(\bs{X}(\tau^-), \tau^-)}{a_k(\bs{X}(\tau^-))} \right) \right],
\end{equation}
where $\mathcal{T}_k(t)$ denotes a set of jump times of the process $N_k$ up to time $t$. 

By construction, $Z^{\bs{\delta}}$ is a non-negative local martingale, and assumption~\eqref{eq:assumption_lik} ensures $Z^{\bs{\delta}}(t)$ is a true martingale (with respect to $\mathbb{P}$). Therefore, $Z^{\bs{\delta}}(t)$ is a valid Radon-Nikodym derivative on $\mathcal{F}_t$, and we can define a new measure $\mathbb{Q}^{\bs{\delta}}$ via
$$
    \mathbb{Q}^{\bs{\delta}}(A) := \EP{ Z^{\bs{\delta}}(t) \mathds{1}_{A} } \text{ for any } A \in \mathcal{F}_t.
$$
Since $Z^{\bs{\delta}}(t) > 0$ ($\mathbb{P}$ almost surely), the measures are equivalent and $\left. \frac{\diff \mathbb{P}}{\diff \mathbb{Q}^{\bs{\delta}}} \right|_{\mathcal{F}_t} = \left( Z^{\bs{\delta}}(t) \right)^{-1} =: L^{\bs{\delta}}(t)$.

\section{Proof of Theorem~\ref{th:HJB}}\label{appendix:HJB}
First, we change the measure in the cost function $J$:
$$
    J(\bs{x},t, \bs{\delta}) = \EQconddelta{ \left( g(\bs{X}(T)) \frac{L^{\bs{\delta}}(T)}{L^{\bs{\delta}}(t)} \right)^2  }{ \bs{X}(t) = \bs{x} } = \EPcond{ \left( g(\bs{X}(T)) \right)^2 \frac{L^{\bs{\delta}}(T)}{L^{\bs{\delta}}(t)}   }{ \bs{X}(t) = \bs{x} },
$$
so the controls $\bs{\delta}$ only appear in the likelihood. Consider a time increment $h > 0$ and apply the dynamic programming principle:
\begin{equation}\label{eq:dpp}
    v(\bs{x},t) = \inf_{\bs{\delta} \in \mathcal{A} } \EPcond{ v(\bs{X}(t+h),t+h) \frac{L^{\bs{\delta}} (t+h)}{L^{\bs{\delta}} (t) } }{ \bs{X}(t) = \bs{x} } 
\end{equation}
The law of total expectation with conditioning on $\bs{X}(t+h)$ leads to
\begin{small}
\begin{align*}
    &\EPcond{ v(\bs{X}(t+h),t+h) \frac{L^{\bs{\delta}} (t+h)}{L^{\bs{\delta}} (t) } }{ \bs{X}(t) = \bs{x} }  \\
    &= v(\bs{x},t + h) \exp \left( \sum_{k=1}^K \int_t^{t+h} [\delta_k(\bs{x},s) - a_k(\bs{x})]  \diff s \right) \left( 1 - \sum_{k=1}^{K} a_k (\bs{x}) h \right) \\
    &\phantom{=} + \sum_{k \in \mathcal{K}(\bs{x})} v(\bs{x}+\boldsymbol{\nu}_k, t+h) \frac{a_k(\bs{x})}{\delta_k(\bs{x}, t)}  a_k(\bs{x}) h \\
    &\phantom{=} + r_{\bs{\delta}}(h),
\end{align*}
\end{small}
here $\mathcal{K}(\bs{x}) := \{ k : a_k(\bs{x}) > 0 \}$ is the set of active reactions from state $\bs{x}$. The remainder $r_{\bs{\delta}}(h) = o(h)$ corresponds to the probability of more than one reaction occurring in $[t,t+h]$. Next, we take a first-order Taylor expansion for the exponential term:
\begin{small}
\begin{align*}
    &\EPcond{ v(\bs{X}(t+h),t+h) \frac{L^{\bs{\delta}} (t+h)}{L^{\bs{\delta}} (t) } }{ \bs{X}(t) = \bs{x} }\\
    &= v(\bs{x},t + h) \left( 1 + \sum_{k=1}^K \left( \delta_k(\bs{x}, t) - a_k(\bs{x}) \right) h + r_{\bs{\delta}}(h) \right) \left( 1 - \sum_{k=1}^{K} a_k (\bs{x}) h\right) \\
    &\phantom{=} + \sum_{k \in \mathcal{K}(\bs{x})} v(\bs{x}+\boldsymbol{\nu}_k, t+h) \frac{a_k^2(\bs{x})}{\delta_k(\bs{x}, t)}  h + r_{\bs{\delta}}(h) . \\
    &=  v(\bs{x},t + h) + v(\bs{x},t + h) \left(  \sum_{k=1}^K  \delta_k(\bs{x}, t) - 2 a_k(\bs{x}) \right) h \\
    &\phantom{=} + \sum_{k \in \mathcal{K}(\bs{x})} v(\bs{x}+\boldsymbol{\nu}_k, t+h)  \frac{a_k^2(\bs{x})}{\delta_k(\bs{x}, t)} h + r_{\bs{\delta}}(h). \\
\end{align*}
\end{small}
Substituting this result back into~\eqref{eq:dpp}, we obtain
\begin{small}
\begin{align*}
    v(\bs{x},t) = \inf_{\bs{\delta} \in \mathcal{A}} \left\{ v(\bs{x},t + h) + v(\bs{x},t + h) \left(  \sum_{k=1}^K  \delta_k(\bs{x}, t) - 2 a_k(\bs{x}) \right) h + \sum_{k \in \mathcal{K}(\bs{x})} v(\bs{x}+\boldsymbol{\nu}_k, t+h) \frac{a_k^2(\bs{x})}{\delta_k(\bs{x}, t)} h + r_{\bs{\delta}}(h) \right\} .
\end{align*}
\end{small}
Finally, we subtract $v(\bs{x},t + h)$ from both sides and take the limit with $h \to 0^{+}$:
\begin{equation}\label{eq:hjb_inf}
    \frac{\diff}{\diff t} v(\bs{x},t) = -\inf_{\bs{\delta} \in \mathcal{A}} \left\{ v(\bs{x},t) \left(  \sum_{k=1}^K  \delta_k(\bs{x}, t) - 2 a_k(\bs{x}) \right) + \sum_{k \in \mathcal{K}(\bs{x})} v(\bs{x}+\boldsymbol{\nu}_k, t) \frac{a_k^2(\bs{x})}{\delta_k(\bs{x}, t)} \right\} .
\end{equation}
In this step, we interchanged the limit and infimum using the admissibility condition~\ref{item:assumption_ratio_bounded}, which gives a uniform convergence $r_{\bs{\delta}}(h)/h\to0$. The infimum is attained at
$$
    \delta_k^{\ast}(\bs{x},t) = a_k(\bs{x}) \sqrt{\frac{v(\bs{x}+\bs{\nu}_k, t)}{v(\bs{x}, t)}}, \quad k = 1,\dots, K.
$$
Note that $\bs{\delta}^{\ast} \in \mathcal{A}$ since $v$ is bounded~\eqref{eq:assumption_v_bounded} (see \cite{corstanje2025guided} for details on~\eqref{eq:assumption_lik}). Substituting the optimal control into~\eqref{eq:hjb_inf} leads to
$$
    \frac{\diff}{\diff t} v(\bs{x},t) = - 2 \sum_{k=1}^K a_k(\bs{x}) \left(  \sqrt{v(\bs{x},t)v(\bs{x}+\bs{\nu}_k,t)} - v(\bs{x},t)  \right).
$$

\section{Proofs of Corollaries~\ref{th:KBE}~and~\ref{cor:zero_var}}
\subsection{Proof of Corollary~\ref{th:KBE}}\label{appendix:proof_HJB_KBE}
Note that $v \geq 0$ by definition, therefore, $u := \sqrt{v}$ is well-defined. Consider the derivative of $u$:
$$
\frac{\diff}{\diff t} u(\bs{x}, t) = \frac{\diff}{\diff t} \sqrt{v(\bs{x}, t)} = \frac{1}{2 \sqrt{v(\bs{x}, t)}} \left( \frac{\diff}{\diff t} v(\bs{x}, t) \right).
$$
The derivative of $v$ satisfies the \ac{HJB}~\eqref{eq:HJB}, therefore,
\begin{align*}
\frac{\diff}{\diff t} u(\bs{x}, t) &= \frac{1}{2 \sqrt{v(\bs{x}, t)}} \left( - 2 \sum_{k=1}^K a_k(\bs{x}) \left(  \sqrt{v(\bs{x},t)v(\bs{x}+\boldsymbol{\nu}_k,t)} - v(\bs{x},t)  \right) \right) \\
&= - \sum_{k=1}^K a_k(\bs{x}) \left( \sqrt{v(\bs{x}+\boldsymbol{\nu}_k,t)} - \sqrt{v(\bs{x},t)}  \right) \\
&= - \sum_{k=1}^K a_k(\bs{x}) \left( {u(\bs{x}+\boldsymbol{\nu}_k,t)} - {u(\bs{x},t)}  \right) .\\
\end{align*}
The terminal condition is $u(\bs{x}, T) = \sqrt{v(\bs{x}, T)} = \abs{g(\bs{x})}$.


\subsection{Proof of Corollary~\ref{cor:zero_var}}\label{appendix:proof_zero_var}
Let us fix the optimal controls $\bs{\delta}^{\ast}$ and the corresponding optimal measure $\mathbb{Q}^{\ast}$. The identity $u(\bs{x}, t) = \sqrt{v (\bs{x}, t)}$ leads to
\begin{align*}
\VarQstar{\left. \abs{g(\bs{X}(T))} \frac{L^{\bs{\delta}^{\ast}}(T)}{L^{\bs{\delta}^{\ast}}(t)} \right| \bs{X}(t) = \bs{x} } &= \EQstarcond{ \left( g(\bs{X}(T)) \frac{L^{\bs{\delta}^{\ast}}(T)}{L^{\bs{\delta}^{\ast}}(t)} \right)^2 }{\bs{X}(t) = \bs{x}} \\
&\phantom{=} - \left( \EQstarcond{\abs{g\left(\bs{X}(T)\right)} \frac{L^{\bs{\delta}^{\ast}}(T)}{L^{\bs{\delta}^{\ast}}(t)} }{\bs{X}(t)=\bs{x}} \right)^2 \\
&= v(\bs{x},t) - \left( u(\bs{x},t) \right)^2 = 0.
\end{align*}
For a strictly positive (or strictly negative) observable $g$, we can omit the absolute value. By taking $(\bs{x},t) = (\bs{x}_0, 0)$, we obtain
$$
\VarQstar{g(\bs{X}(T)) {L^{\bs{\delta}^{\ast}}(T)}} = 0.
$$

\section{Proof of Theorem~\ref{th:error_var}}\label{appendix:error}
We aim to bound the \ac{IS} variance:
$$
    \VarQt{g(\bs{X}(T))L^{\widetilde{\bs{\delta}}}(T)}
    = \EQt{ \left( g(\bs{X}(T))L^{\widetilde{\bs{\delta}}}(T) \right)^2 }
    - \left( \EQt{g(\bs{X}(T))L^{\widetilde{\bs{\delta}}}(T)} \right)^2.
$$
Using~\eqref{eq:IS_expectation} and~\eqref{eq:zero_var2}, we can write this using the cost function $J$ as
\begin{equation}\label{eq:var_cost_diff}
    \VarQt{g(\bs{X}(T)) L^{\widetilde{\bs{\delta}}}(T)}
    = 
    J(\bs{x}_0, 0, \widetilde{\bs{\delta}}) - J(\bs{x}_0, 0, \bs{\delta}^{\ast}),
\end{equation}
where $J(\bs{x}_0, 0, \bs{\delta}^{\ast}) = v(\bs{x}_0, 0)$ is the optimal cost. 

Repeating the derivation from Appendix~\ref{appendix:HJB} but without the infimum, we obtain that the cost function $J$ with arbitrary fixed control $\bs{\delta} \in \mathcal{A}$ satisfies the following \ac{ODE}
\begin{small}
\begin{equation}\label{eq:hjb_cost}
    -\frac{\diff}{\diff t} J(\bs{x},t, \bs{\delta})  = J(\bs{x},t,\bs{\delta}) \left(  \sum_{k=1}^K  \delta_k(\bs{x}, t) - 2 a_k(\bs{x}) \right) + \sum_{k\in\mathcal{K}(\bs{x})} J(\bs{x}+ \boldsymbol{\nu}_k,t,\bs{\delta}) \frac{a_k^2(\bs{x})}{\delta_k(\bs{x}, t)}
\end{equation}
\end{small}
with the terminal condition $J(\bs{x},T,\bs{\delta}) = g^2(\bs{x})$. Here and throughout the proof, we use the convention $\frac{0}{0}=1$. Define $e(\bs{x},t) := J(\bs{x},t, \widetilde{\bs{\delta}}) - J(\bs{x},t, \bs{\delta}^{\ast})$, then the variance~\eqref{eq:var_cost_diff} is equal to $e(\bs{x}_0,0)$. Subtracting the integral form of equation~\eqref{eq:hjb_cost} for controls $\widetilde{\bs{\delta}}$ and $\bs{\delta}^{\ast}$, we obtain
\begin{small}
\begin{align*}
    e(\bs{x},t) = \int_t^T \sum_{k\in\mathcal{K}(\bs{x})} \Bigg[ 
        &\left( J(\bs{x},s,\widetilde{\bs{\delta}}) \widetilde{\delta}_k(\bs{x}, s) - J(\bs{x},s,\bs{\delta}^{\ast}) {\delta}_k^{\ast}(\bs{x}, s) \right) \\
        &- 2 a_k(\bs{x}) e(\bs{x},s)  \\
        &+ \left( \frac{a_k^2(\bs{x})}{\widetilde{\delta}_k(\bs{x}, s)} J(\bs{x}+\boldsymbol{\nu}_k,s,\widetilde{\bs{\delta}}) - \frac{a_k(\bs{x})}{\delta_k^{\ast}(\bs{x}, s)} J(\bs{x}+\boldsymbol{\nu}_k,s,\bs{\delta}^{\ast}) \right)
    \Bigg] \diff s.
\end{align*}
\end{small}
Next, we add and subtract $J(\bs{x},s,\bs{\delta}^{\ast}) \widetilde{\delta_k}(\bs{x},s) + \frac{a_k^2(\bs{x})}{\widetilde{\delta}_k(\bs{x}, s)} J(\bs{x}+\boldsymbol{\nu}_k,s,\bs{\delta}^{\ast})$ to the expression in square brackets and use~\eqref{eq:HJB_controls}. After rearranging the terms, we obtain the following:
\begin{small}
\begin{align}\label{eq:error_integral}
    e(\bs{x},t) = \int_t^T \sum_{k\in\mathcal{K}(\bs{x})}
    \Bigg[ 
        \left( \widetilde{\delta}_k(\bs{x},s) - 2 a_k(\bs{x}) \right) e(\bs{x},s) &+ \frac{a_k^2(\bs{x})}{\widetilde{\delta}_k(\bs{x},s)} e(\bs{x}+\bs{\nu}_k,s) \\
        &+ J(\bs{x},s,\bs{\delta}^{\ast}) \frac{\left( \widetilde{\delta}_k(\bs{x},s) - \delta^{\ast}_k(\bs{x},s) \right)^2}{\widetilde{\delta}_k(\bs{x}, s)} 
    \Bigg] \diff s \notag
\end{align}
\end{small}
Let us bound the first two terms in the square brackets using $c_g \leq \widetilde{u} \leq C_g$, $e\geq 0$, and~\eqref{eq:assumption_a_bounded}:
\begin{small}
\begin{align*}
    &\left( \widetilde{\delta}_k(\bs{x},s) - 2 a_k(\bs{x}) \right) e(\bs{x},s) \leq a_k(\bs{x}) \frac{ C_g}{c_g} e(\bs{x},s), \\
    &\frac{a_k^2(\bs{x})}{\widetilde{\delta}_k(\bs{x},s)} e(\bs{x}+\bs{\nu}_k,s) \leq a_k(\bs{x}) \frac{C_g}{c_g} e(\bs{x}+\bs{\nu}_k,s).
\end{align*}
\end{small}
For the last term in~\eqref{eq:error_integral}, we consider two cases according to~\eqref{eq:delta_tilde}. 
\begin{itemize}
\item 
If $\bs{x} \in \mathsf{X}_{\bs{n},k}$, we apply the triangle inequality and $c_g \leq u \leq C_g$:
\begin{small}
\begin{align*}
    J(\bs{x},s,\bs{\delta}^{\ast}) \frac{\left( \widetilde{\delta}_k(\bs{x},s) - \delta^{\ast}_k(\bs{x},s) \right)^2}{\widetilde{\delta}_k(\bs{x}, s)} 
    &= a_k(\bs{x}) \frac{\Big( \widetilde{u}(\bs{x}+\bs{\nu}_k,s) {u}(\bs{x},s) - {u}(\bs{x}+\bs{\nu}_k,s) \widetilde{u}(\bs{x},s) \Big)^2}{\widetilde{u}(\bs{x}+\bs{\nu}_k,s) \widetilde{u}(\bs{x},s)} \\
    &\leq \frac{a_k(\bs{x})}{c_g^2} \Big( \abs{ \widetilde{u}(\bs{x}+\bs{\nu}_k,s) - u(\bs{x}+\bs{\nu}_k,s)} u(\bs{x},s)  \\ 
    &\qquad\qquad + u(\bs{x}+\bs{\nu}_k,s) \abs{ u(\bs{x},s) - \widetilde{u}(\bs{x},s) } \Big)^2 \\
    &\leq 4 a_k(\bs{x}) \frac{C_g^2}{c_g^2} \varepsilon^2.
\end{align*}
\end{small}

\item 
Otherwise, the controls are trivial, $\widetilde{\delta}_k(\bs{x}, t) = a_k(\bs{x})$, and  we apply~\eqref{eq:u_decay}:
\begin{small}
\begin{align*}
    J(\bs{x},s,\bs{\delta}^{\ast}) \frac{\left( \widetilde{\delta}_k(\bs{x},s) - \delta^{\ast}_k(\bs{x},s) \right)^2}{\widetilde{\delta}_k(\bs{x}, s)} = a_k(\bs{x})  \left( u(\bs{x}) - u(\bs{x}+\bs{\nu}_k) \right)^2 \leq a_k(\bs{x}) \varepsilon^2.
\end{align*}
\end{small}
\end{itemize}
The first case has a larger bound; therefore, we can further use it for both cases.

Substituting all bounds back to~\eqref{eq:error_integral} and taking $\norm{\cdot}_{\infty}$ with respect to $\bs{x}$, we obtain
\begin{small}
 \begin{align*}
     \norm{e(\cdot,t)}_{\infty} \leq \int_t^T \left[ \frac{2 C_a C_g}{c_g} \norm{e(\cdot,s)}_{\infty} + \frac{4 C_a C_g^2}{c_g^2} \varepsilon^2 \right] \, \diff s \leq \frac{4 C_a C_g^2}{c_g^2} \varepsilon^2 \cdot (T-t) + \int_t^T \frac{2 C_a C_g}{c_g} \norm{e(\cdot,s)}_{\infty} \, \diff s  
 \end{align*}   
\end{small}
One can show that $\norm{e(\cdot, t)}_{\infty} = \| J(\bs{x},t, \widetilde{\bs{\delta}}) - J(\bs{x},t, \bs{\delta}^{\ast}) \|_{\infty}$ is finite using~\eqref{eq:likelihood} and the finiteness of $g,a_k,\widetilde{\bs{\delta}}$. Finally, we apply Gr\"{o}nwall inequality \cite{smith1985singular} for $t \mapsto \norm{e(\cdot,t)}_{\infty}$
\begin{small}
\begin{align*}
    \norm{e(\cdot, t)}_{\infty} \leq \frac{4 C_a C_g^2}{c_g^2}  \frac{\exp \left(  \frac{2 C_a C_g}{c_g} (T-t) \right) - 1}{\frac{2 C_a C_g}{c_g}} \cdot \varepsilon^2 \leq \frac{2 C_g}{c_g} \left( \exp  \left( \frac{2 C_a C_g}{c_g} (T-t) \right) - 1 \right) \cdot \varepsilon^2.
\end{align*}
\end{small}
This in particular gives an upper bound for $e(\bs{x}_0, 0)$ and implies the required statement~\eqref{eq:variance_bound} with
$$
    C_{\text{var}} = \frac{2 C_g}{c_g} \left( \exp \left(  \frac{2 C_a C_g}{c_g} T \right) - 1 \right).
$$

\end{document}